\documentclass[journal,twoside,web]{ieeecolor}
\usepackage{generic}
\usepackage{cite}
\usepackage{amsmath,amssymb,amsfonts}
\usepackage{algorithmic}
\usepackage{graphicx}
\usepackage{algorithm,algorithmic}
\usepackage{hyperref}
\usepackage{booktabs} 
\usepackage{multirow} 
\hypersetup{hidelinks=true}
\usepackage[table]{xcolor}
\usepackage{etoolbox}
\definecolor{lightgreen}{RGB}{220,240,220}
\usepackage{textcomp}
\def\BibTeX{{\rm B\kern-.05em{\sc i\kern-.025em b}\kern-.08em
    T\kern-.1667em\lower.7ex\hbox{E}\kern-.125emX}}
\begin{document}
\title{DTA: Decoupled Two-Stage Vision-Language Alignment Method for Long-Tailed Dermoscopic Skin Lesion Classification}
\author{Jintong Gao, He Zhao, \IEEEmembership{Senior Member, IEEE}, Dongsheng Wang, and Dandan Guo
\thanks{This work was supported in part by the National Natural Science Foundation of China under Grant 62306125. (Corresponding author: Dandan Guo.)}
\thanks{Jintong Gao is with the School of Artificial Intelligence, Jilin University, Changchun 130000, China (e-mail: gaojt23@mails.jlu.edu.cn).}
\thanks{He Zhao is with the Commonwealth Scientific and Industrial Research Organisation (CSIRO), Data61, Australia, and also with Monash University, Melbourne 3000, Australia (e-mail: he.zhao@csiro.au).}
\thanks{Dongsheng Wang is with the College of Computer Science and Software Engineering, Shenzhen University, Shenzhen 518000, China (e-mail: wds@stu.xidian.edu.cn).}
\thanks{Dandan Guo is with the School of Artificial Intelligence, Jilin University, Changchun 130000, China (e-mail: guodandan@jlu.edu.cn).}
\thanks{This work has been submitted to the IEEE for possible publication. Copyright may be transferred without notice, after which this version may no longer be accessible.}
}

\maketitle

\begin{abstract}
Skin lesion classification remains challenging due to severe class imbalance and the domain gap between natural and medical images. 
Vision-language model CLIP offers a promising direction by aligning visual and textual representations. 
However, our empirical analysis reveals that the domain gap between natural and dermoscopic skin images, while simultaneously optimizing both modalities, leads to suboptimal embedding structures.
To address this issue, we propose a Decoupled Two-stage vision-language Alignment method for long-tailed dermoscopic skin lesion classification (DTA), which explicitly decouples textual and visual optimization. 
In the first stage, we reconstruct a structured text embedding space via hierarchy-aware semantic constraints, forming discriminative semantic anchors. 
Then, we freeze the text encoder and guide the vision encoder to align with these anchors through prototype alignment and structure-consistency objectives. 
It preserves semantic structure and aligned embedding spaces under long-tailed distributions.
Extensive experiments on four datasets demonstrate that ours consistently outperforms long-tailed-based and VLM-based methods for long-tailed dermoscopic skin lesion classification. 
\end{abstract}


\section{Introduction}

\begin{figure}[!t]
  \centering
  \includegraphics[width=\columnwidth]{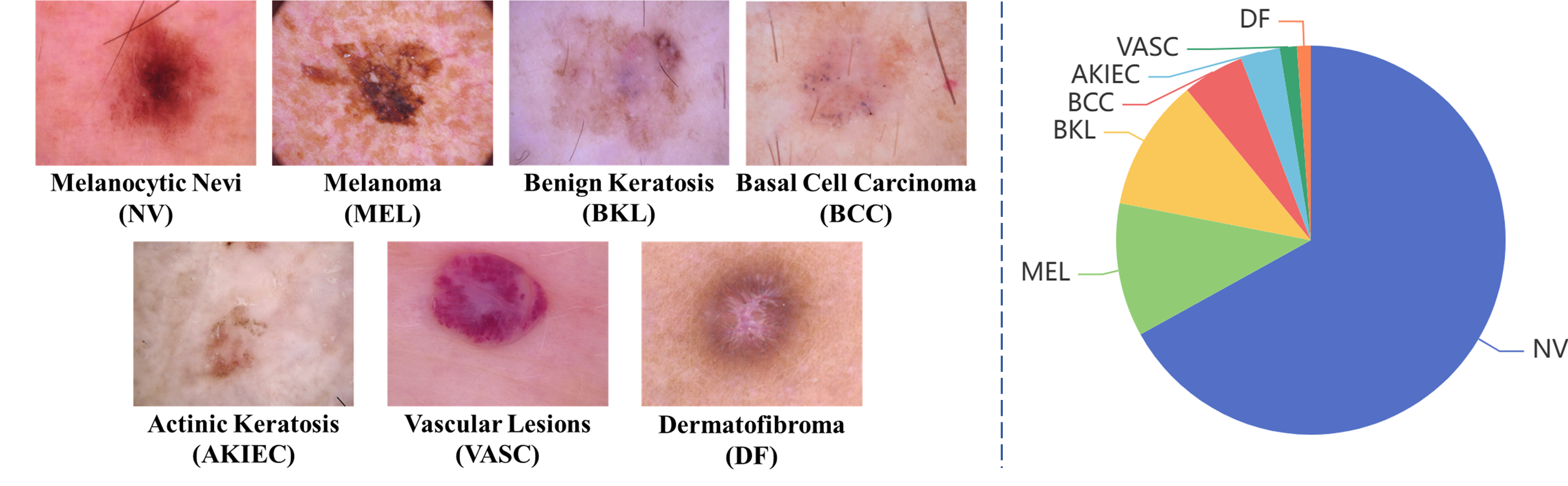} 
  \caption{Dermoscopic images and class distribution on HAM10000 dataset. The left panel presents diagnostic instances, including Melanocytic Nevi (NV), Melanoma (MEL), Benign Keratosis (BKL), Basal Cell Carcinoma (BCC), Actinic Keratosis (AKIEC), Vascular Lesions (VASC), and Dermatofibroma (DF). The right panel illustrates the long-tailed class distribution of skin dataset, where NV dominates the majority of samples while several classes contain only limited samples.}
  \label{fig:data and distribution}
\end{figure}

\IEEEPARstart{S}{kin} lesion classification is a fundamental task in computer-aided dermatological diagnosis, particularly for the detection of melanoma and other high-risk malignancies~\cite{esteva2017dermatologist, yu2017automated, xie2017melanoma}. Clinical studies have shown that the prognosis of melanoma strongly depends on the stage at diagnosis, and early detection can significantly improve survival compared with advanced-stage diagnosis~\cite{siegel2023cancer}. In clinical practice, diagnosis mainly relies on dermoscopic images, which provide detailed visual patterns of skin lesions. 
However, dermoscopic images often exhibit subtle inter-class differences and high intra-class variability, making accurate classification challenging even for experienced dermatologists \cite{zhang2019attention}. 
Besides visual ambiguity, skin lesion datasets usually follow a long-tailed distribution, where common benign classes dominate the data while rare but clinically critical malignant classes are severely underrepresented.
For example, as illustrated in Fig.~\ref{fig:data and distribution}, the benign NV class accounts for the majority of samples on HAM10000, whereas the malignant MEL class contains substantially fewer instances.
Such an imbalance tends to bias models toward majority classes and leads to unreliable performance on rare classes. This issue is particularly problematic in medical scenarios, where misclassification of malignant lesions may cause severe diagnostic risks. Therefore, long-tailed dermoscopic skin lesion classification remains an important and challenging problem.

To alleviate class imbalance, a large number of long-tailed learning methods have been developed, including re-sampling~\cite{under1,under2,OLTR,oversample3,oversample4}, re-weighting~\cite{LDAM,BALMS,Meta-weight-net,guo2022_reweighting}, and representation learning~\cite{TSC,HCL,Paco}. These methods have achieved promising results on natural image benchmarks and have also been adapted to dermoscopic skin lesion classification. 
However, most existing approaches primarily operate on visual features and are insufficient for skin lesion analysis. 
More importantly, accurate diagnosis usually depends not only on image appearance but also on higher-level semantic knowledge about lesion classes and their relationships. Existing visual-only methods fail to effectively exploit such semantic cues, which limits their ability to learn robust and discriminative representations for rare classes.

Recently, vision-language models (VLMs), represented by CLIP~\cite{CLIP}, have shown remarkable transferability by aligning images and texts in a shared embedding space. This paradigm provides a promising solution for medical image analysis, since textual descriptions can offer semantic priors to guide visual representation learning. Nevertheless, directly applying CLIP to long-tailed skin lesion classification remains suboptimal. On the one hand, zero-shot CLIP suffers from a severe domain gap between natural images and dermoscopic images, resulting in entangled visual features and poor class discrimination~\cite{MONet,DermSense}. 
On the other hand, our analysis in Sec.~\ref{subsec:clip_variants} shows that fully fine-tuning both the vision and text encoders on limited medical data often destroys the semantic structure of the textual space, thereby weakening its ability to serve as reliable guidance for visual learning. In other words, jointly optimizing both modalities does not necessarily yield optimal representations for long-tailed skin lesion classification.

These observations reveal a key challenge in adapting VLMs to long-tailed dermatological tasks: the text encoder should provide structured semantic guidance, while the vision encoder should adapt to the skin domain without disrupting such semantics. Motivated by this, we propose a \textbf{D}ecoupled \textbf{T}wo-stage vision-language \textbf{A}lignment method for long-tailed dermoscopic skin lesion classification (\textbf{DTA}). The core idea is to explicitly decouple text-space reconstruction from visual adaptation. In the first stage, we optimize the text encoder to construct a structured semantic embedding space, where class-wise text features act as semantic anchors. To achieve this, we introduce a hierarchy-aware regularization based on dermatological relationships, which preserves inter-class semantics while enhancing textual discriminability. In the second stage, we freeze the optimized text encoder and adapt the vision encoder to align visual features with these anchors. We further design prototype alignment and structure-consistency objectives to encourage both cross-modal alignment and relational consistency across classes. Our method offers three main advantages. First, it avoids the semantic collapse of the textual space caused by full joint fine-tuning. Second, it enables the vision encoder to exploit structured semantic guidance for rare classes under long-tailed distributions. Third, it provides a simple yet effective way to improve both cross-modal alignment and class discrimination in skin lesion classification.

In summary, our main contributions are threefold:
\begin{itemize}
\item Our empirical analysis confirms the domain gap between natural and skin images. Simultaneously optimizing both modalities leads to suboptimal embedding structures in VLMs.
\item We propose DTA, a decoupled two-stage vision-language framework that first constructs structured semantic anchors in the text space and then uses them to guide visual representation learning.
\item We introduce hierarchy-aware semantic reconstruction and anchor-guided alignment objectives, which effectively improve cross-modal consistency and class discrimination on long-tailed skin lesion datasets.
\end{itemize}

\section{Related Works}

\subsection{Visual-based Long-Tailed Classification}

Long-tailed learning has been widely studied to address severe class imbalance in image classification. 
Existing methods mainly consist of data re-balancing, representation learning, and optimization strategies. 
Data-based methods adjust the training distribution through over-sampling~\cite{oversample3,oversample4}, under-sampling~\cite{under1,under2}, semantic augmentation~\cite{m2m,OLTR}, and mixup-based variants~\cite{Remix,OTmix}. 
Representation-level methods aim to learn balanced and discriminative features~\cite{BBN,DisA}, such as decoupled training~\cite{Decoupling} and multi-expert learning~\cite{RIDE}. 
Optimization-based methods re-weight samples or classes~\cite{Meta-weight-net,BALMS,guo2022_reweighting}, reshape decision boundaries with logit adjustment~\cite{Logit}, or enhance minority representations through contrastive learning~\cite{TSC,HCL,Paco}.
Despite their success on natural images, these methods remain limited for the medical domain. 
Dermatological images often exhibit blurred boundaries, irregular shapes, diverse colors, subtle inter-class differences, and high intra-class variability, making purely visual re-balancing insufficient for learning robust discriminative features.

\subsection{Visual-based Long-Tailed Skin Lesion Classification}

Learning balanced representations from the long-tailed perspective is an effective solution to the skin lesion classification problem, which can be divided into data-level, representation-level, and decision-level.
Data-level methods modify the training distribution through re-sampling \cite{109,111,121,125}, data augmentation \cite{104, 105}, GAN-based synthesis \cite{99,100}, and diffusion-based generation \cite{ISIO}. 
Representation-level methods aim to learn more discriminative features under long-tailed distributions \cite{93,95,119}. 
Attention-based and hybrid architectures improve feature extraction \cite{85,118} and capture global contextual information \cite{88}. 
Recent works leverage contrastive learning to enhance intra-class consistency and inter-class separability, further improving representation quality \cite{ECL,BIIGMA-Net}. 
BPaco \cite{BPaCo} proposes a balanced parametric contrastive objective tailored for medical data.
Decision-level methods focus on learning the loss function or decision boundary \cite{114,yao2022single,yue2023toward}. 
Cost-sensitive learning assigns higher weights to minority classes \cite{82,83}. 
More advanced approaches include hybrid loss formulations \cite{119} and long-tailed learning strategies \cite{LDAM, 122}. 
In addition, hierarchy-aware models \cite{HPDT} consider prototypical decision trees by incorporating class relationships.
Despite these efforts, most methods remain confined to visual cues, limiting their ability to handle complex semantic ambiguity in long-tailed skin lesion classification.

\subsection{Vision-language Models for Long-Tailed Skin Lesion}

Vision-language models (VLMs)~\cite{CLIP} have demonstrated strong transferability by aligning visual and textual representations.
This paradigm provides a promising direction for medical image analysis, where textual descriptions can serve as semantic guidance to enhance visual understanding, especially under data-scarce and imbalanced scenarios.
Recently, medical VLMs have been developed to improve cross-modal representation learning.
BioViL~\cite{BioViL}, MedCLIP~\cite{MedCLIP}, and PubMedCLIP~\cite{PubMedCLIP} leverage large-scale medical image-text pairs for classification, segmentation, or visual question answering (VQA).
However, their pre-training data are primarily sourced from radiology images (e.g., chest X-rays), which are not tailored for the skin domain.

Considering skin lesion classification, some works extend VLMs by incorporating additional modalities (e.g., patient metadata or clinical images)~\cite{meta1,meta2,meta3}.
However, incorporating patient-related information poses risks of privacy leakage \cite{sohail2021multilevel}.
Existing skin-specific VLM approaches remain limited. MONet~\cite{MONet} learns concept-level representations from dermatological image-text pairs to enhance interpretability.
DermSense~\cite{DermSense} and GPT-CBM~\cite{GPT-CBM} rely on external large language models (e.g., ChatGPT~\cite{ChatGPT}) to generate textual descriptions, leading to increased computational overhead.
In addition, several long-tailed VLMs methods can be transferred to skin lesion classification \cite{LIFT,BALLAD}.
However, these methods largely overlook the characteristics of dermatological images, limiting their effectiveness in skin lesion scenarios.

Different from prior works, our method focuses on a vision-language framework based solely on dermatological images without requiring metadata or external models.
By explicitly decoupling the optimization of visual and textual encoders and introducing structured semantic guidance, our approach effectively addresses the challenges of long-tailed distribution and cross-modal misalignment for skin lesion classification.

\section{Preliminaries}
\label{sec:preliminaries}

\subsection{Long-Tailed Skin Lesion Classification}
\label{subsec:long_tail}
In skin lesion datasets, the training set $\mathcal{D} = \{(x_i, y_i)\}_{i=1}^{N}$ exhibits severe class imbalance across $C$ classes. 
Let $n_c$ be the number of samples for class $c$, satisfying $N = \sum_{c=1}^{C} n_c$ and $n_1 \geq n_2 \geq \cdots \geq n_C$. 
In the context of skin lesion diagnosis, the long-tailed distribution is particularly pronounced: common benign lesions (e.g., Melanocytic Nevus (NV)) dominate the dataset, while rare malignant cases (e.g., Melanoma (MEL)) are severely underrepresented. 
This imbalance necessitates specialized strategies to ensure equitable performance across all diagnostic classes.

\subsection{Contrastive Language-Image Pretraining (CLIP)}
\label{subsec:clip}
CLIP is a vision-language model pretrained on large-scale natural image-text data. 
It employs a vision encoder $\Theta_v$ and a text encoder $\Theta_t$ trained jointly with a contrastive objective to align visual and textual representations.
Specifically, given a mini-batch of size $B$, let $\mathbf{e}^v_i = f_v(x_i; \Theta_v)$ denote the visual embedding of image $x_i$, and $\mathbf{e}^t_i = f_t(t_i; \Theta_t)$ denote the text embedding of with prompt $t_i$, e.g., ``a photo of a \{class\}''.
The contrastive loss functions for image-to-text and text-to-image matching are defined as:
\begin{align}
p_{i,j}^{\text{I2T}} &= 
\frac{\exp( {\mathbf{e}^v_i}^\top \mathbf{e}^t_j )}
{\sum_{k=1}^{B} \exp( {\mathbf{e}^v_i}^\top \mathbf{e}^t_k )}, \\
p_{i,j}^{\text{T2I}} &= 
\frac{\exp( {\mathbf{e}^t_i}^\top \mathbf{e}^v_j)}
{\sum_{k=1}^{B} \exp( {\mathbf{e}^t_i}^\top \mathbf{e}^v_k )}, \\
\mathcal{L}_{\text{CLIP}} &= 
-\frac{1}{2B} \sum_{i=1}^{B} 
\left( \log p_{i,i}^{\text{I2T}} + \log p_{i,i}^{\text{T2I}} \right).
\label{eq:clip}
\end{align}
Here, ${\mathbf{e}^v_i}^\top \mathbf{e}^t_j$ denotes the cosine similarity between the image and text embeddings.
Given a image $x$ with visual embedding $\mathbf{e}^v = f_v(x; \Theta_v)$, the prediction probability for class $c$ is:
\begin{align}
p(y=c \mid x) = \frac{\exp( {\mathbf{e}^v}^\top \mathbf{e}^t_c)}{\sum_{k=1}^{C} \exp( {\mathbf{e}^v}^\top \mathbf{e}^t_k)}.
\label{eq:prediction}
\end{align}
While CLIP demonstrates impressive zero-shot transfer capabilities on natural image benchmarks, its performance on domain-specific tasks such as skin lesion classification is often limited.
We further discuss the embedding space of CLIP for skin lesion classification in the section below.

\section{Motivating Observations and Analysis}
\label{subsec:clip_variants}

To better understand the challenges of adapting CLIP to skin lesion classification, we analyze two strategies: zero-shot inference and full fine-tuning. For zero-shot inference, we follow the procedure described in Eq.~\ref{eq:prediction} using the pre-trained CLIP model (ViT-B/32 backbone) directly on the HAM10000 test set. 
For full fine-tuning, we jointly update all parameters of both vision and text encoders on the HAM10000 training set using the standard CLIP contrastive loss in Eq.~\ref{eq:clip}.

\begin{figure*}[!t]
  \centering
  \begin{minipage}[t]{\linewidth}
    \centering
    \includegraphics[width=\linewidth]{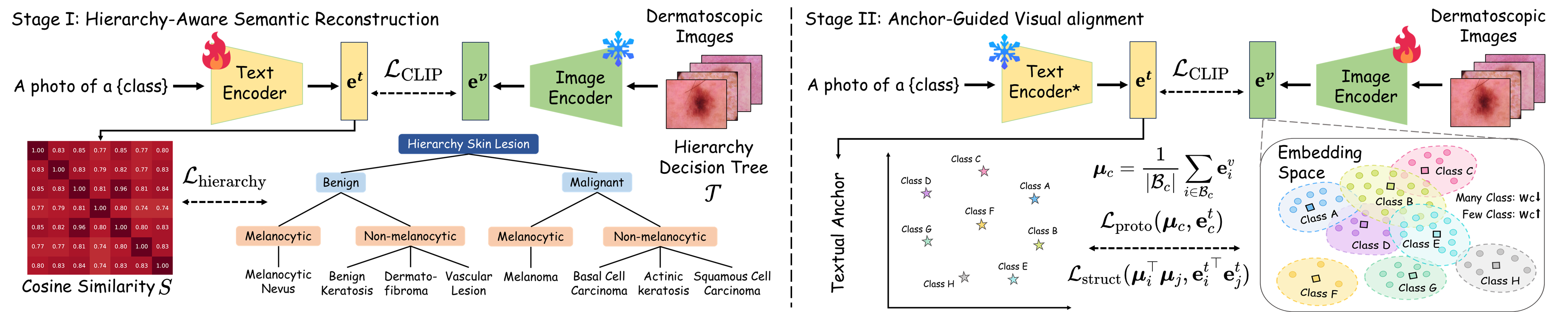} 
    (a) Overview architecture
  \vspace{0.1cm}
  \end{minipage}
  \begin{minipage}[t]{0.3\linewidth}
    \centering
    \includegraphics[width=\linewidth]{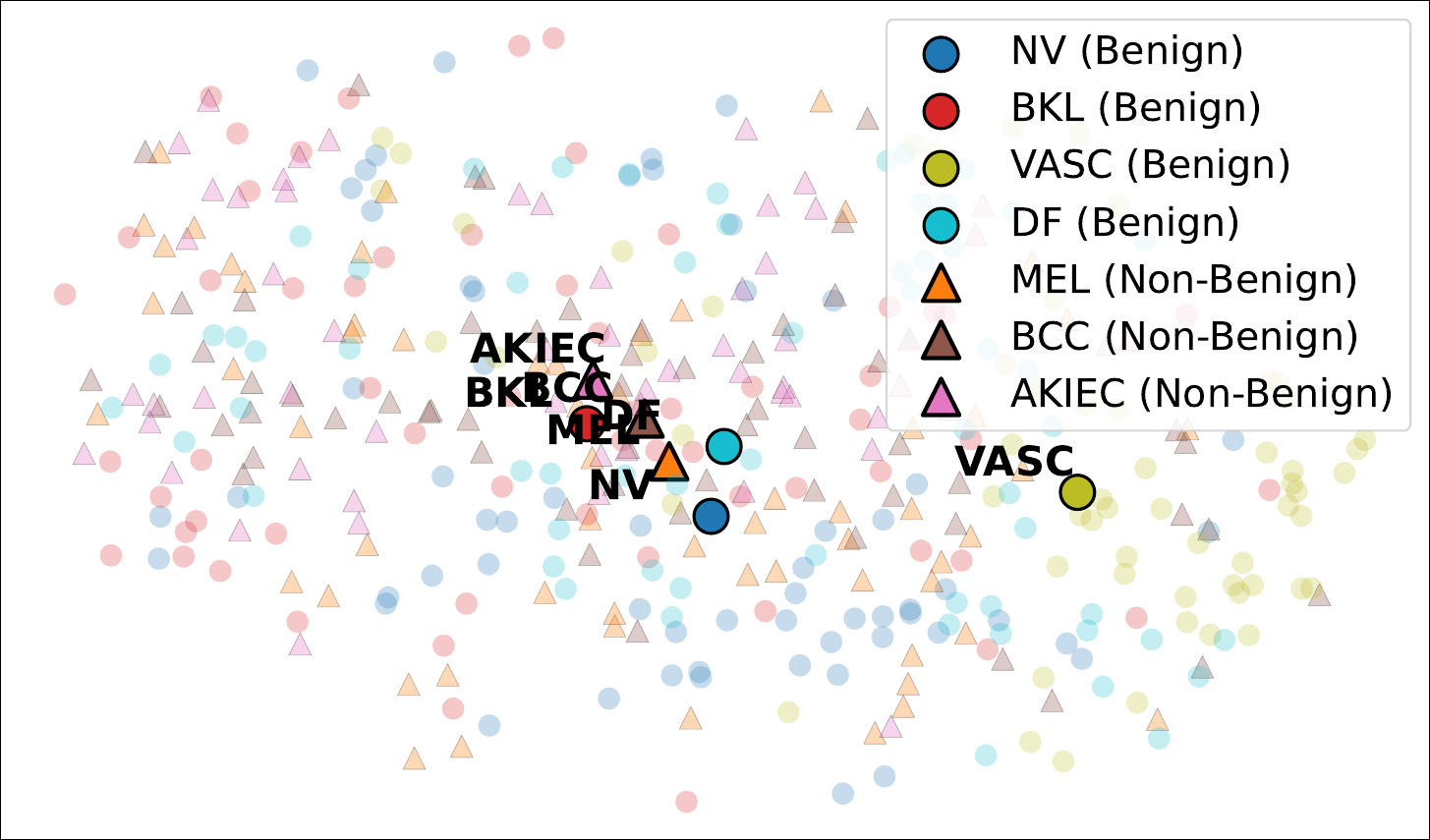} 
    (b) Zero-shot
  \end{minipage}
  \hfill
  \begin{minipage}[t]{0.3\linewidth}
    \centering
    \includegraphics[width=\linewidth]{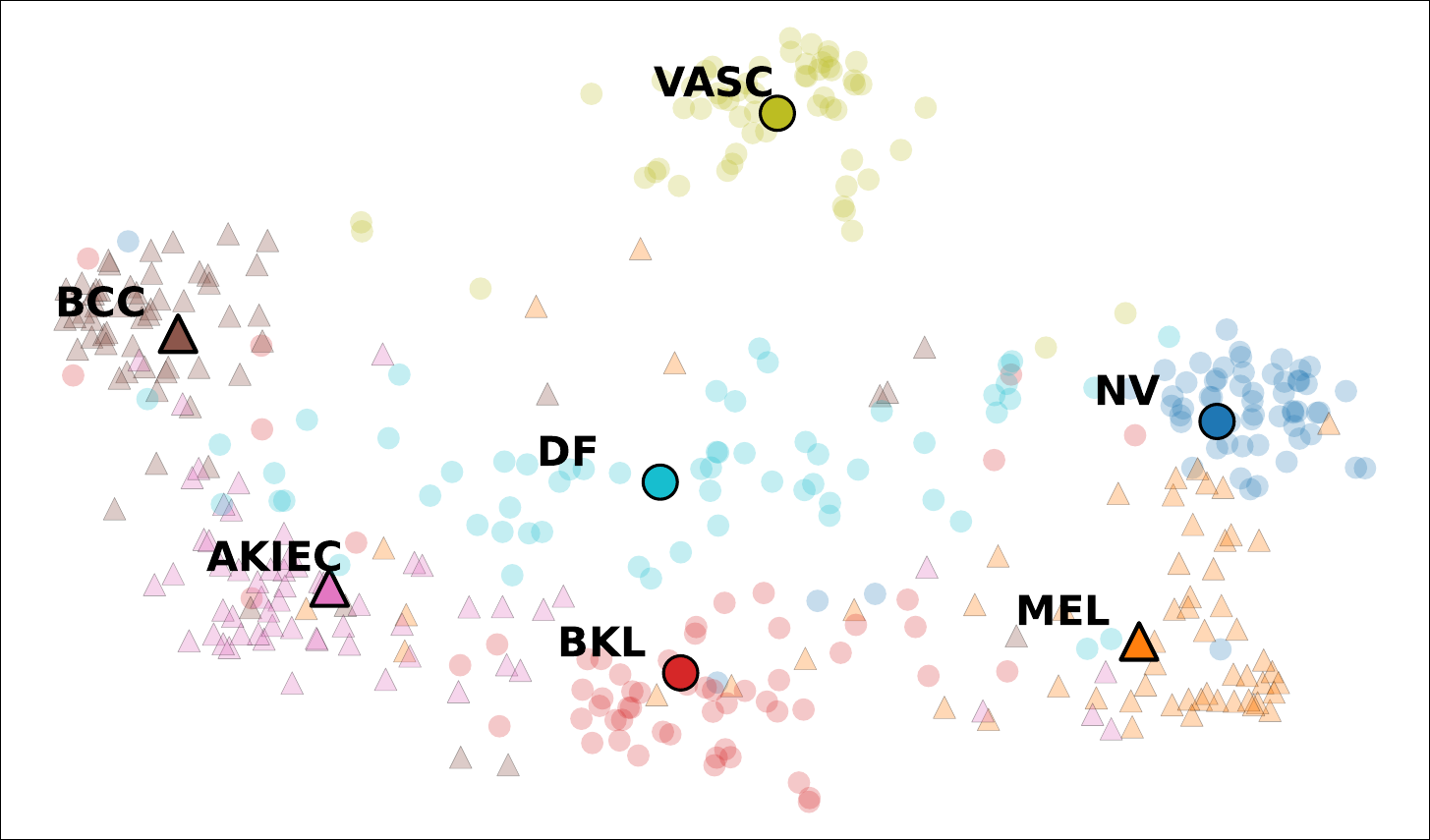}
    (c) Full fine-tuning
  \end{minipage}
  \hfill
  \begin{minipage}[t]{0.3\linewidth}
    \centering
    \includegraphics[width=\linewidth]{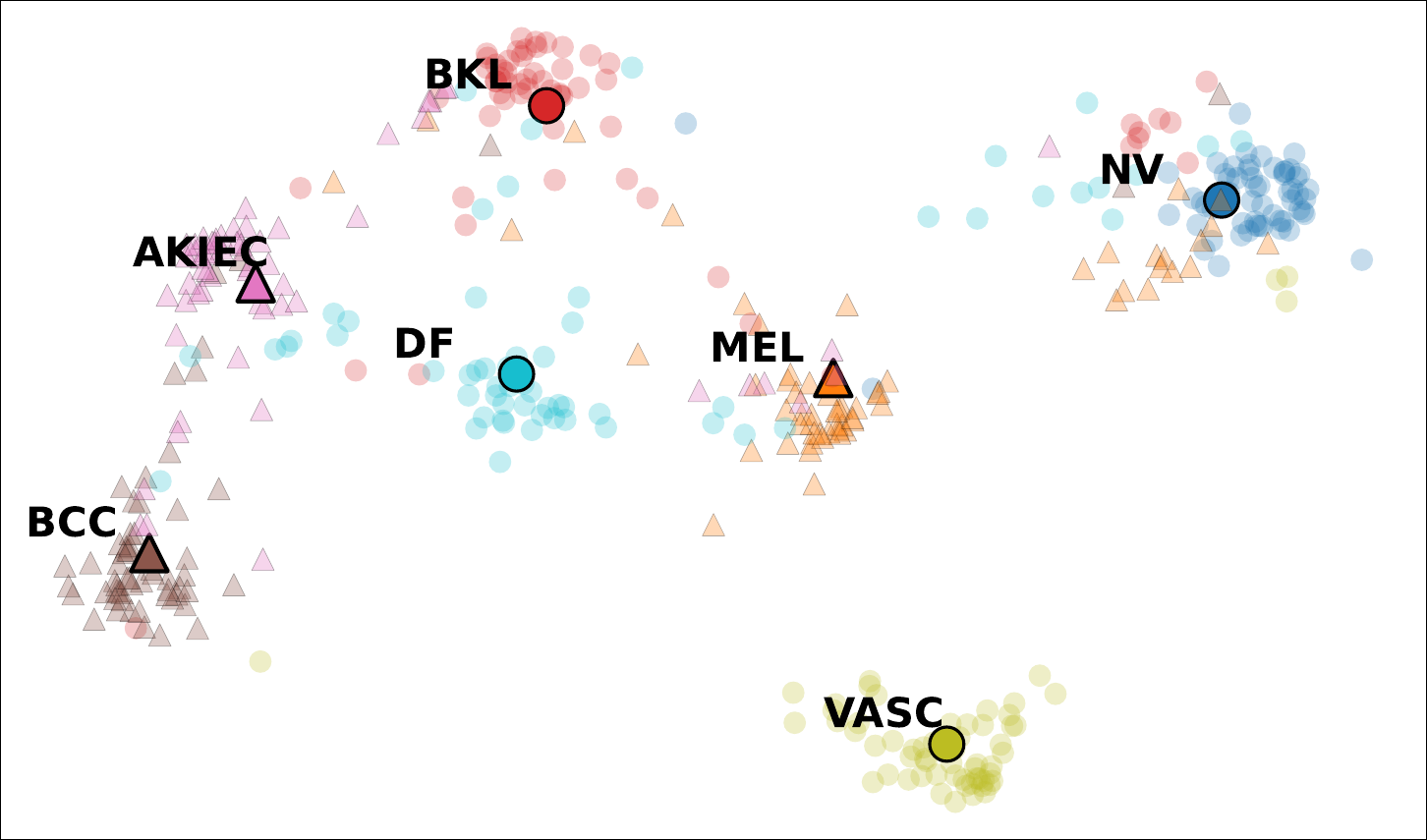}
    (d) Ours
  \end{minipage} 

  \begin{minipage}[t]{0.32\linewidth}
    \centering
    \includegraphics[width=\linewidth]{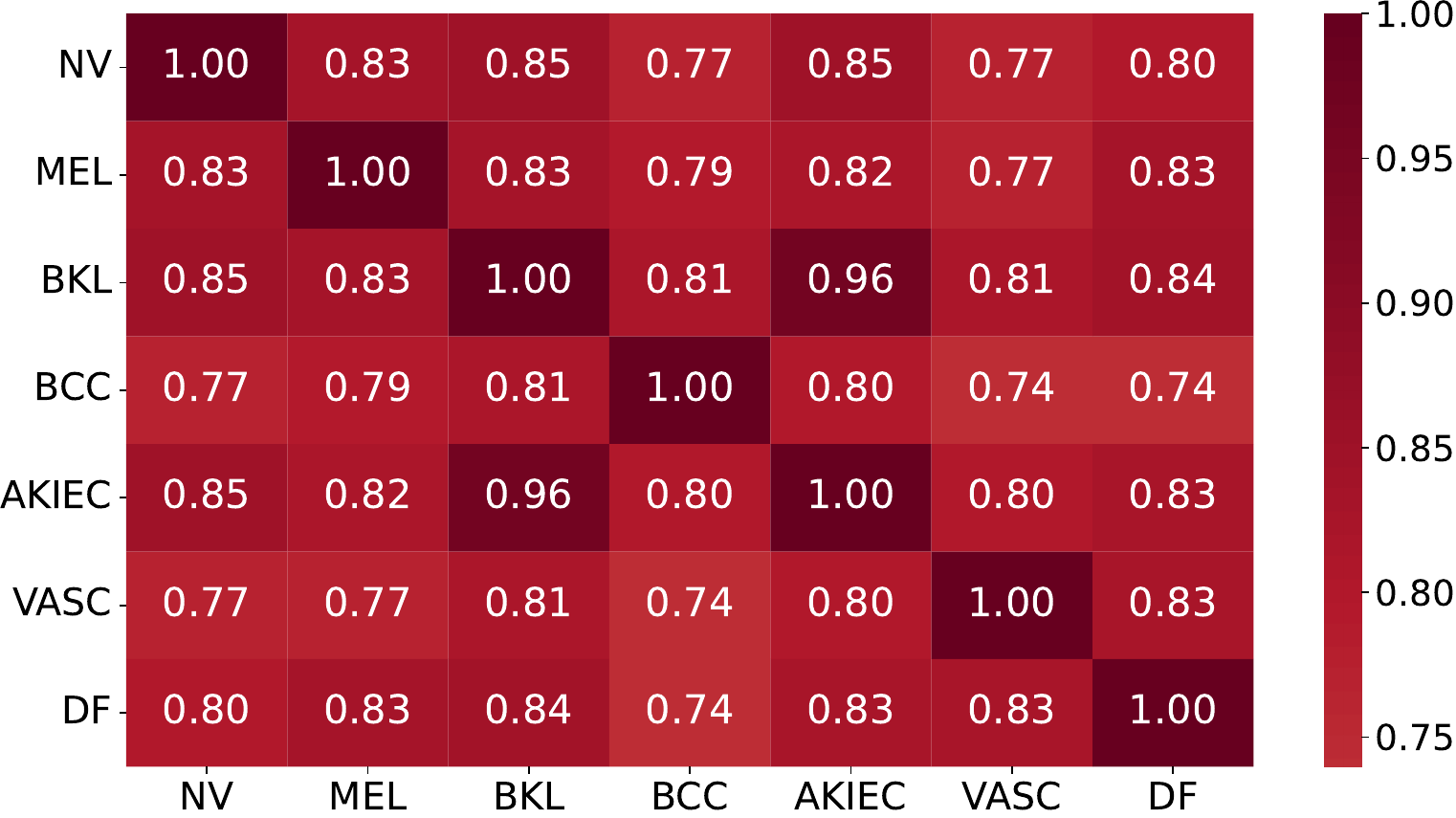}
    (e) Zero-shot
  \end{minipage}
  \hfill
  \begin{minipage}[t]{0.32\linewidth}
    \centering
    \includegraphics[width=\linewidth]{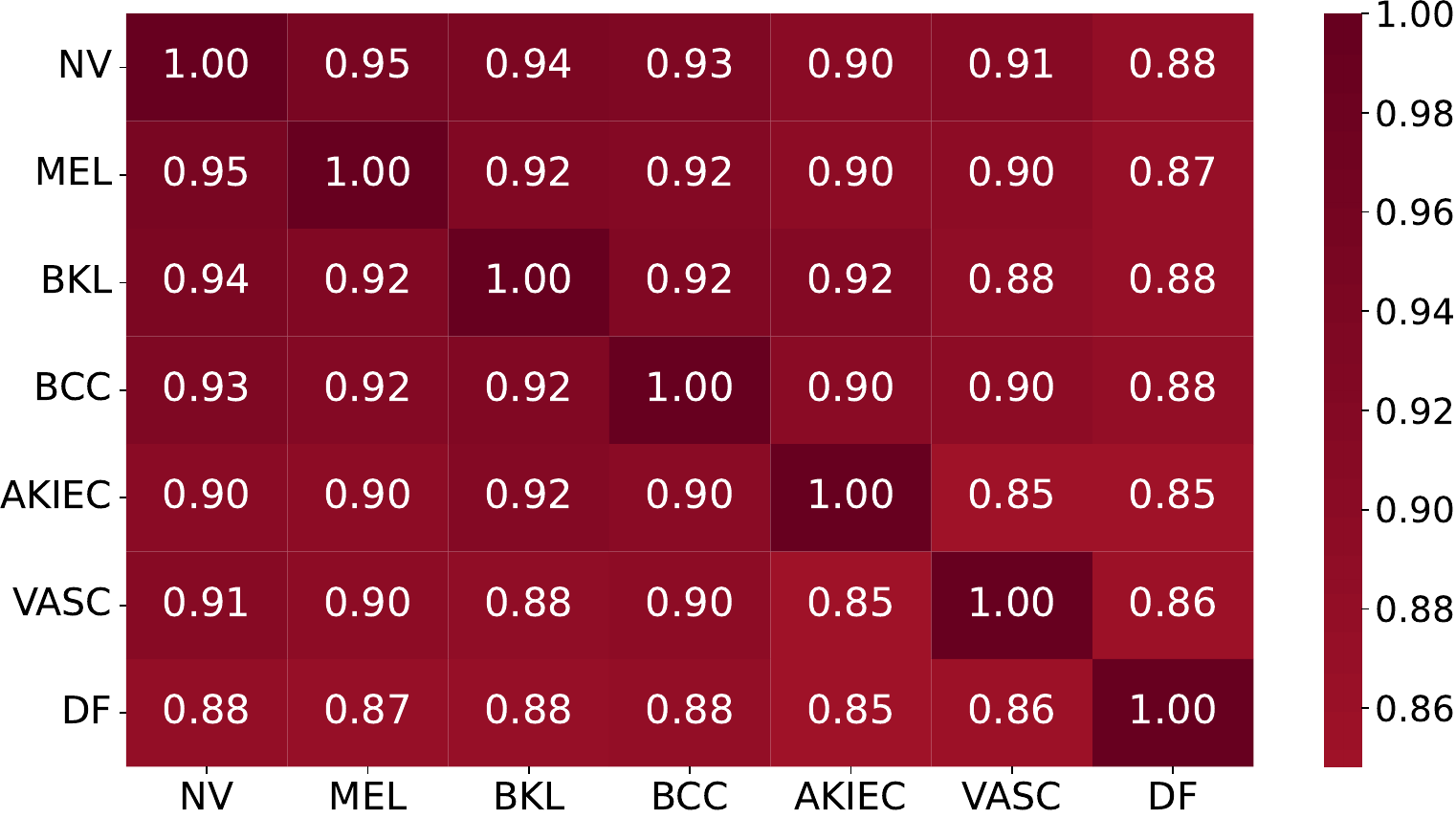}
    (f) Full fine-tuning
  \end{minipage}
  \hfill
  \begin{minipage}[t]{0.32\linewidth}
    \centering
    \includegraphics[width=\linewidth]{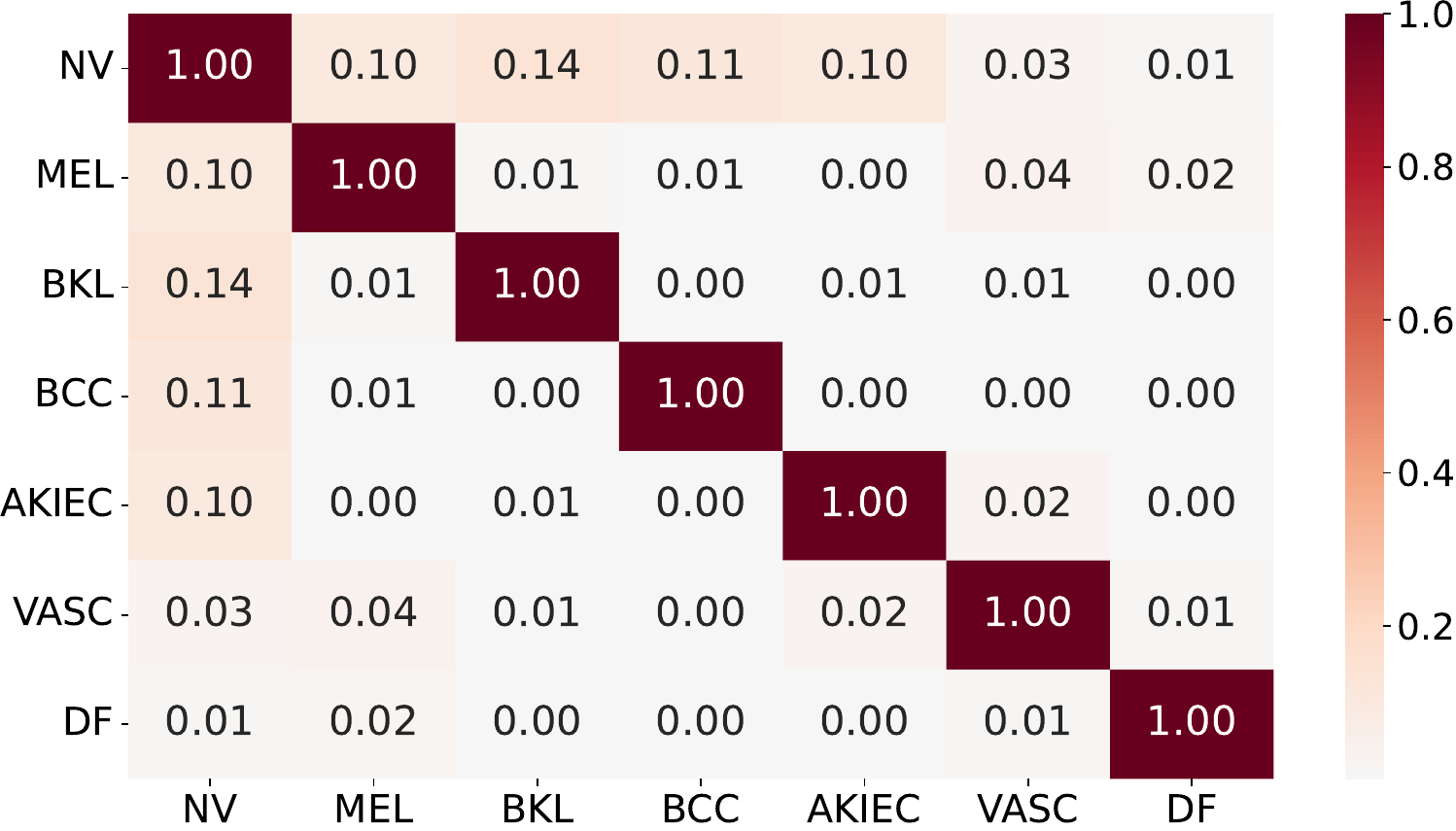}
    (g) Ours
  \end{minipage}

  \caption{(a) Overview of the proposed framework. In the Stage I, the vision encoder is frozen and the text encoder is optimized with hierarchy-aware regularization.
  In the Stage II, the text encoder is frozen and the vision encoder is trained through cross-modal prototype and structure-consistency objectives, guided by semantic anchors.
  (b-g) Embedding-space analysis on HAM10000. Upper (b)–(d): t-SNE visualizations of visual embedding spaces. Bottom (e)–(g): Pairwise cosine similarity matrices of class-wise text embeddings.}
  \label{fig:tsne_text_image}
\end{figure*}

\subsection{Visual Embedding Space Analysis}

We first examine the visual embedding spaces using t-SNE visualization in Figure~\ref{fig:tsne_text_image} (b)-(d).
For zero-shot CLIP, all classes are completely intertwined with no discernible cluster structure, and class prototypes collapse near the center. 
It indicates that the pre-trained vision encoder fails to extract discriminative features for skin lesions. 
Full fine-tuning substantially improves the visual space: most classes form distinct clusters, but some classes, such as Benign Keratosis (BKIEC) and Dermatofibroma (DF), exhibit partial overlap at cluster boundaries. 
In contrast, ours achieves the cleanest separation, with all classes forming compact, well-isolated clusters and prototypes precisely anchored at cluster centers.

\subsection{Text Embedding Space Analysis}

Next, we discuss the text embedding spaces via pairwise cosine similarity matrices of class-wise textual.
As shown in Figure~\ref{fig:tsne_text_image} (e)-(g), zero-shot CLIP yields uniformly high off-diagonal similarities ranging from 0.74 to 0.96, making it difficult to distinguish between benign and malignant categories.
Generic CLIP text features lack fine-grained discriminability for dermatological classes. 
Surprisingly, full fine-tuning paradoxically exacerbates this issue: off-diagonal similarities rise further, with NV and MEL becoming nearly indistinguishable (similarity 0.95). 
It suggests that simultaneously learning both encoders reduces the semantic structure of the textual space. 
Ours achieves significant separation, with off-diagonal similarities approaching zero, indicating that a distinct textual class is effectively decoupled. 
It corroborates the effectiveness of our two-stage design.

\subsection{Quantitative Analysis}
To have a closer look, we complement several quantitative metrics. 
Let $\mathbf{e}^v_{i,c}$ denote the visual embedding of the $i$-th sample from class $c$, and $\boldsymbol{\mu}_c = \frac{1}{n_c}\sum_{i=1}^{n_c} \mathbf{e}^v_{i,c}$ be the class-wise visual prototype, where $n_c$ is the number of samples in class $c$. 
The global mean is $\boldsymbol{\mu}_G = \frac{1}{C}\sum_{c=1}^{C} \boldsymbol{\mu}_c$.
The within-class scatter trace ($\operatorname{Tr}(\Sigma_W)$) measures the average squared distance of samples to their class prototype:
\begin{align}
\operatorname{Tr}(\Sigma_W) = \frac{1}{C}\sum_{c=1}^{C} \left( \frac{1}{n_c}\sum_{i=1}^{n_c} \|\mathbf{e}^v_{i,c} - \boldsymbol{\mu}_c\|_2^2 \right),
\end{align}
where smaller values indicate more compact clusters.
The between-class scatter trace ($\operatorname{Tr}(\Sigma_B)$) measures the separation among class prototypes:
\begin{align}
\operatorname{Tr}(\Sigma_B) = \frac{1}{C}\sum_{c=1}^{C} \|\boldsymbol{\mu}_c - \boldsymbol{\mu}_G\|_2^2,
\end{align}
where larger values indicate better class separation.
The within-between ratio (WR) quantifies the relative magnitude of intra-class to inter-class scatter:
\begin{align}
\text{WR} = \frac{\operatorname{Tr}(\Sigma_W)}{\operatorname{Tr}(\Sigma_B)},
\end{align}
with values approaching zero indicating the ideal neural collapse geometry, where embeddings collapse to class prototypes that form a simplex Equiangular Tight Frame \cite{NeuralCollapse}.
For the textual space, we analogously compute $\operatorname{Tr}(\Sigma_B^{\text{text}})$ using the text prototypes $\mathbf{e}^t_c$, where larger values indicate better separation among class-wise text embeddings.

Finally, the alignment score measures the average cosine similarity between each image embedding and its corresponding class text prototype:
\begin{align}
\text{Align} = \frac{1}{N}\sum_{i=1}^{N} \frac{{\mathbf{e}^v_i}^\top \mathbf{e}^t_{y_i}}{\|\mathbf{e}^v_i\|_2 \|\mathbf{e}^t_{y_i}\|_2}.
\end{align}

\begin{table}[!t]
\centering
\caption{Quantitative analysis (\%) of CLIP on HAM10000 / ISIC-2019. \textbf{Bold} indicates the best result}
\label{tab:baseline_metrics_percent}
\begin{tabular}{lcc>{\columncolor{lightgreen}}c}
\toprule
\textbf{Metric} & \textbf{Zero-shot} & \textbf{Full-tuning} & \textbf{Ours} \\
\midrule
Accuracy $\uparrow$ & 21.90 / 18.52 & 79.05 / 76.50 & \textbf{85.24 / 79.51} \\
\midrule
$\operatorname{Tr}(\Sigma_W)\downarrow$ & \textbf{14.81 / 16.91} & 18.04 / 19.17 & 18.52 / 30.98 \\
$\operatorname{Tr}(\Sigma_B)\uparrow$ & 1.40 / 1.12 & 22.35 / 20.61 & \textbf{38.17 / 39.91} \\
WR$\downarrow$ & 1056.74 / 1507.65 & 80.70 / 93.02 & \textbf{48.53 / 77.63} \\
$\operatorname{Tr}(\Sigma_B^{\text{text}})\uparrow$ & 15.96 / 15.79 & 7.62 / 8.52 & \textbf{88.23 / 90.11} \\
Align$\uparrow$ & 32.16 / 31.47 & 27.98 / 33.55 & \textbf{53.88 / 57.88} \\
\bottomrule
\end{tabular}
\end{table}

Table~\ref{tab:baseline_metrics_percent} reports these metrics for zero-shot CLIP, full fine-tuning, and Ours. Zero-shot CLIP yields completely entangled visual features with an extremely high WR, confirming that the vision encoder fails to separate skin lesion classes. 
Furthermore, the modal alignment is also weak. 
The domain gap between natural and skin images renders zero-shot CLIP ineffective for this task.
Full fine-tuning improves visual features markedly. However, this improvement comes at a cost: the textual deteriorates significantly, confirming that jointly updating both encoders erases the structured semantic information from pre-training, and the alignment score decreases.
In contrast, our method achieves superior performance on multiple fronts, benefiting from our decoupled modality design and the proposed hierarchical and alignment-based losses.

In summary, our empirical analysis confirms the two main challenges. 
First, zero-shot CLIP suffers from complete failure of visual feature extraction due to the domain gap between natural and skin images. 
Second, while full fine-tuning achieves strong visual discrimination, it compromises the semantic structure of the text space—demonstrating that simultaneously optimizing both modalities does not consistently produce the best representations in both embedding spaces. 
Neither approach adequately addresses both challenges, motivating our proposed two-stage method described in the next section.

\section{Method Overview}
\label{subsec:overview}

In the section, we propose a \textbf{D}ecoupled \textbf{T}wo-stage vision-language \textbf{A}lignment method for long-tailed dermoscopic skin lesion classification (\textbf{DTA}), a two-stage training paradigm that explicitly decouples text-space reshaping and image-space adaptation, where the overall framework is shown in Figure~\ref{fig:tsne_text_image}(a).
In Stage I, we learn the text semantics with a hierarchical regularizer for structured semantic anchors.
Then, Stage II freezes the text encoder and optimizes only the visual encoder with prototype and separation alignment losses.

\subsection{Stage I: Hierarchy-Aware Semantic Reconstruction}
\label{subsec:stage1}

Motivated by the analysis in the above section, we observe that textual semantic degradation limits CLIP adaptation for dermatological classification.
Jointly optimizing the text and vision encoders tends to disrupt the text embedding structure, weakening its guidance for visual learning. 
This issue is more pronounced under long-tailed distributions, where minority classes lack sufficient visual supervision and thus rely more on stable semantic guidance.


Accordingly, in this stage, we freeze the vision encoder $\Theta_v$ and optimize the text encoder $\Theta_t$ to learn discriminative text representations. 
For further enhancing the discriminability of the text embeddings while encoding meaningful inter-class relationships, 
we introduce a hierarchy-aware decision tree $\mathcal{T}$, which incorporates clinically relevant structures in dermatology (see Figure~\ref{fig:tsne_text_image} (a)). 
Specifically, $\mathcal{T}$ is organized as a hierarchical tree with two decision levels above the class nodes: 
(1) benign vs. malignant, and (2) melanocytic vs. non-melanocytic. 
Then, the semantic relationship between any two classes $c_i$ and $c_j$ is quantified by a distance matrix $\mathbf{D} \in \mathbb{R}^{C \times C}$ defined on the hierarchy $\mathcal{T}$. 
Specifically, each entry $D_{i,j} = d(c_i, c_j)$ represents the number of edges along the shortest path between classes $c_i$ and $c_j$.
Intuitively, sibling nodes (i.e., classes sharing the same parent) have shorter distances with stronger semantic similarity, 
while classes separated at higher levels of the hierarchy exhibit larger distances with weaker relationships. 
For example, $d(\text{Dermatofibroma}, \text{Vascular Lesion}) = 2$, whereas $d(\text{Melanocytic Nevus}, \text{Melanoma}) = 6$.

In this way, the matrix $\mathbf{D}$ provides a simple yet effective measure of inter-class semantic similarity, 
which is independent of sample frequency and thus particularly suitable for long-tailed settings.
To incorporate this structured semantic prior into optimization, 
we further transform the distance matrix $\mathbf{D}$ into a continuous similarity matrix $\mathbf{M} \in \mathbb{R}^{C \times C}$:
\begin{align}
\label{eq:sim_matrix}
M_{i,j} = \phi \cdot \exp(-\beta \cdot D_{i,j}),
\end{align}
where $\phi$ is a scaling factor and $\beta > 0$ controls the decay rate of similarity with respect to the hierarchical distance. 
It maps discrete tree distances into a smooth and differentiable similarity space.

To enforce the text embeddings to follow this structured semantic space, 
we introduce a hierarchical loss $\mathcal{L}_{hierarchy}$ as a regularizer, 
which aligns the pairwise similarity \cite{SimPLE,bao2018classification} of text embeddings with the target similarity matrix $\mathbf{M}$:
\begin{align}
\label{eq:l_h}
\mathcal{L}_{\text{hierarchy}} = \frac{1}{C(C-1)}\sum_{i=1}^C \sum_{j\ne{i}, j=1}^{C-1} \max(0, S_{i,j} - M_{i,j}),
\end{align}
where $S_{i,j} = \mathrm{cos}(\mathbf{e}^t_i, \mathbf{e}^t_j)= \frac{{\mathbf{e}^t_i}^\top {\mathbf{e}^t_j}}{\|\mathbf{e}^t_i\|_2 \|\mathbf{e}^t_j\|_2}$ with cosine distance although other choices are possible, 
and $\mathbf{e}^t_i = f_t(t_i, \Theta_t)$ represents the text embedding for class $i$.
The optimization objective for Stage I is defined as:
\begin{align}
\label{eq:stage1_loss}
\mathcal{L}_{\text{Stage-I}} = \mathcal{L}_{\text{CLIP}} + \lambda_1 \mathcal{L}_{\text{hierarchy}},
\end{align}
where $\mathcal{L}_{CLIP}$ is the contrastive loss defined in \eqref{eq:clip}, and $\lambda_1$ indicates the hyper-parameter for balancing the contrastive and hierarchical losses.

\subsection{Stage II: Anchor-Guided Visual alignment}

Once the semantic anchors are established, Stage II aims to adapt visual representations toward these fixed anchors in the embedding space. 
In this stage, the optimized text encoder $\Theta_t^*$ is frozen ($\text{grad}(\Theta_t^*) \gets \text{False}$), 
so that the structured semantic space learned in Stage I can be preserved as a stable reference. 
The vision encoder $\Theta_v$ is then optimized to adapt the visual features to this fixed semantic structure.
Rather than further updating both modalities, Stage II mainly focuses on transferring the structured semantic knowledge from the text space to the visual space. 
Now, the visual encoder is guided by stable class-level semantics, which helps reduce representation shift during alignment and improves robustness across classes.

To align with the class-level semantic anchors, we perform visual adaptation at the class level.
This is particularly important under long-tailed distributions, where individual minority samples often produce unstable visual features due to limited sample sizes. 
By averaging features within each class, class-wise prototypes provide a more reliable approximation of the visual class center, suppress sample-level variation, and facilitate more balanced visual representation.

For a given batch $\mathcal{B} = \{(x_i, y_i)\}_{i=1}^{B}$, where $y_i \in \{1, \dots, C\}$, the visual embedding of each sample is denoted as $\mathbf{e}^v_i = f_v(x_i, \Theta_v)$, where $f_v$ represents the vision encoder. Accordingly, the class-wise visual prototype for class $c$ is defined as the mean embedding of all samples belonging to that class within the batch:
\begin{align}
\boldsymbol{\mu}_c = \frac{1}{|\mathcal{B}_c|} \sum_{i \in \mathcal{B}_c} \mathbf{e}^v_i, \quad \text{where } \mathcal{B}_c = \{i \mid y_i = c\}.
\end{align}

Based on these class-wise visual prototypes, we first introduce a prototype alignment loss to explicitly pull each visual class center toward its corresponding textual anchor $\mathbf{e}^t_c$: \begin{align} \label{eq:proto_loss} \mathcal{L}_{\text{proto}} = \frac{1}{C} \sum_{c=1}^{C} w_c \cdot \left(1 - \frac{\boldsymbol{\mu}_c^\top \mathbf{e}^t_c}{\|\boldsymbol{\mu}_c\|_2 \|\mathbf{e}^t_c\|_2}\right), \end{align} where $w_c = \frac{\frac{1}{n_c^r}}{\sum_{k=1}^{C} \frac{1}{n_k^r}}$ is a class-balancing weight with smoothness ratio $r>0$. When $r=1$, it reduces to inverse class frequency, while $r=1/2$ corresponds to a smoothed version. As $r$ increases, minority classes receive relatively larger weights than majority classes.
It assigns stronger corrective signals to underrepresented classes for improving the performance of minority-class representations under long-tailed distributions.

\begin{algorithm}[t]
\caption{Medical Two-stage Anchor-guided CLIP}\label{alg:alg1}
\begin{algorithmic}[1]
\REQUIRE Image-text pairs $\mathcal{D}$, hierarchy tree $\mathcal{T}$, pre-trained CLIP parameters $\{\Theta_v, \Theta_t\}$, learning rates $\eta_1, \eta_2$, hyper-parameters $\lambda_{1}, \lambda_{2}, \lambda_{3}, \phi, \beta$.
\ENSURE Fine-tuned CLIP model $\{\Theta_v^*, \Theta_t^*\}$.

\textbf{Stage I: Hierarchy-Aware Semantic Reconstruction}
\STATE Freeze visual encoder: $\text{grad}(\Theta_v) \gets \text{False}$;
\FOR{step $s = 1$ \textbf{to} $S$}
    \STATE Compute text embeddings $\mathbf{e}^t = f(t; \Theta_t^s)$ and visual features $\mathbf{e}^v = f(x; \Theta_v)$;
    \STATE $\Theta_t^{s+1} \gets \Theta_t^{s} - \eta_1 \nabla_{\Theta_t^{s}} (\mathcal{L}_{\text{CLIP}} + \lambda_{1} \mathcal{L}_{\text{hierarchy}}(\phi,\beta))$;
\ENDFOR

\textbf{Stage II: Anchor-Guided Visual alignment}
\STATE Set $\Theta_t^* \gets \Theta_t^{S+1}$;
\STATE Freeze text encoder: $\text{grad}(\Theta_t^*) \gets \text{False}$;
\FOR{step $e = 1$ \textbf{to} $E$}
    \STATE Compute text embeddings $\mathbf{e}^t = f(t; \Theta_t^*)$ and visual features $\mathbf{e}^v = f(x; \Theta_v^e)$;
    \STATE $\Theta_v^{e+1} \gets \Theta_v^{e} - \eta_2 \nabla_{\Theta_v^{e}} (\mathcal{L}_{\text{CLIP}} + \lambda_2 \mathcal{L}_{\text{proto}} + \lambda_3 \mathcal{L}_{\text{struct}})$; 
\ENDFOR
\STATE Set $\Theta_v^* \gets \Theta_v^{E+1}$;
\RETURN $\{\Theta_v^*, \Theta_t^*\}$.
\end{algorithmic}
\label{alg1}
\end{algorithm}

However, only aligning each visual prototype with its corresponding textual anchor is not sufficient, since balanced representation learning also requires preserving meaningful inter-class relationships. 
Therefore, we further enforce consistency between visual-prototype similarities and structured textual similarities.
\begin{align}
\label{eq:sep_loss}
\mathcal{L}_{\text{struct}} = \frac{1}{C(C-1)} \sum_{i=1}^{C} \sum_{j \neq i} w_i w_j \cdot \Delta_{i,j}^2,
\end{align}
where
\begin{align}
\Delta_{i,j} = \frac{\boldsymbol{\mu}_i^\top \boldsymbol{\mu}_j}{\|\boldsymbol{\mu}_i\|_2 \|\boldsymbol{\mu}_j\|_2} - \frac{{\mathbf{e}^t_i}^\top \mathbf{e}^t_j}{\|\mathbf{e}^t_i\|_2 \|\mathbf{e}^t_j\|_2},
\end{align}
and $w_i$ and $w_j$ follow the same definition as in Eq.~\ref{eq:proto_loss}, which places greater emphasis on rare classes and preserves relational structure during training.

Intuitively, $\mathcal{L}_{\text{proto}}$ minimizes the modality gap by pulling each visual prototype toward its textual anchor, while $\mathcal{L}_{\text{struct}}$ preserves the visual embedding structure by enforcing relational consistency.

The complete optimization objective for Stage II combines the contrastive loss with the two alignment-based regularization terms:
\begin{align}
\label{eq:stage2_loss}
\mathcal{L}_{\text{Stage-II}} = \mathcal{L}_{\text{CLIP}} + \lambda_2 \mathcal{L}_{\text{proto}} + \lambda_3 \mathcal{L}_{\text{struct}},
\end{align}
where $\lambda_2$ and $\lambda_3$ control the strengths of prototype alignment and structure consistency, respectively. 
Stage II not only reduces the cross-modal discrepancy at the class level, but also transfers the structured semantic organization learned in Stage I into the visual space.

In summary, our two-stage design explicitly decouples semantic reconstruction from visual adaptation. 
Stage I establishes structured textual anchors with enhanced class discriminability, and Stage II transfers this semantic structure to the visual space through class-level alignment and relational consistency. 
Consequently, our method yields more discriminative visual representations while preserving stable semantic guidance, thereby improving robustness for both common and rare dermatological images.

\section{Experiments}
\label{sec:experiments}

\subsection{Datasets and Evaluation Metrics}
\label{subsec:datasets}

We evaluate the proposed method on four publicly available long-tailed dermoscopic skin lesion datasets: HAM10000 \cite{ISIC-1,ISIC-2}, ISIC-2019 \cite{ISIC-1,ISIC-2,ISIC2019}, BCN20000 \cite{BCN20000}, and Derm7pt \cite{Derm7pt}. 
HAM10000 contains 10,015 dermoscopic images from 7 diagnostic classes, including Melanoma (MEL), Melanocytic Nevus (NV), Basal Cell Carcinoma (BCC), Actinic Keratosis (AKIEC), Benign Keratosis (BKL), Dermatofibroma (DF), and Vascular Lesion (VASC). ISIC-2019 further introduces an additional Squamous Cell Carcinoma (SCC) class, resulting in 25,331 dermoscopic images across 8 classes. BCN20000 contains 12,413 dermoscopic images with the same 8-category setting as ISIC-2019, while Derm7pt provides 1,011 dermoscopic images grouped into 5 diagnostic classes, including NV, MEL, BCC, Seborrheic Keratosis (SK), and Miscellaneous (MISC).

For all datasets, we preserve the long-tailed distribution in the training split and construct class-balanced test sets to ensure fair evaluation across classes. The training class distributions of HAM10000, ISIC-2019, BCN20000, and Derm7pt are [6645, 1053, 1039, 454, 267, 82, 55], [12742, 4389, 3190, 2491, 734, 495, 120, 106], [4156, 2807, 2759, 1088, 687, 381, 74, 61], and [546, 223, 68, 16, 13], respectively. Following standard long-tailed recognition settings, the imbalance factor is defined as $\rho = \frac{n_{\max}}{n_{\min}}$, corresponding to $\rho =$120, 120, 68, and 42 for the four datasets, respectively.

To comprehensively assess model performance, we report overall accuracy, average precision, macro F1-score, and class-wise accuracy on many-shot, medium-shot, and few-shot subsets. Following \cite{LIFT}, classes are partitioned according to the number of training samples. For HAM10000, classes with more than 1000 samples are regarded as many-shot classes, whereas classes with fewer than 100 samples are treated as few-shot classes. For ISIC-2019, the corresponding thresholds are 3000 and 300 samples, respectively. For BCN20000, classes containing more than 2000 samples are defined as many-shot classes, while those with fewer than 200 samples are considered few-shot classes. Similarly, Derm7pt adopts thresholds of 200 and 50 samples for many-shot and few-shot partitioning, respectively. The remaining classes are treated as medium-shot classes.

\begin{table*}[!t]
\centering
\setlength{\tabcolsep}{4.5pt}
\caption{Comparison results(\%) on HAM10000 and ISIC-2019. \textbf{bold} indicates the best result}
\label{tab:isic_combined}
\begin{tabular}{l l c c c c c c c c c c c c}
\toprule
\multirow{2}{*}{\textbf{Methods}} & \multirow{2}{*}{\textbf{Backbone}} & \multicolumn{6}{c}{\textbf{HAM10000}} & \multicolumn{6}{c}{\textbf{ISIC-2019}} \\
\cmidrule(lr){3-8} \cmidrule(lr){9-14}
 & & \textbf{Overall} & \textbf{Many} & \textbf{Medium} & \textbf{Few} & \textbf{Precision} & \textbf{F1} & \textbf{Overall} & \textbf{Many} & \textbf{Medium} & \textbf{Few} & \textbf{Precision} & \textbf{F1} \\
\midrule
\multicolumn{14}{l}{\textbf{Training from scratch}} \\
\midrule
ERM      & ResNet-50 & 72.38 & 76.67 & 75.83 & 62.50 & 78.78 & 72.67 & 69.45 & 88.22 & 62.41 & 51.88 & 74.64 & 69.05 \\
LDAM-DRW~\cite{LDAM} & ResNet-50 & 73.10 & 73.89 & 74.17 & 70.83 & 77.22 & 73.31 & 69.55 & 85.71 & 59.90 & 59.78 & 74.79 & 69.29 \\
BBN~\cite{BBN}      & ResNet-50 & 73.33 & 69.44 & 75.83 & 76.67 & 77.16 & 73.56 & 72.93 & 81.70 & 62.41 & \textbf{75.56} & 74.92 & 72.97 \\
cRT~\cite{Decoupling}  & ResNet-50 & 74.05 & 75.56 & 76.67 & 69.17 & 78.57 & 74.28 & 71.80 & 85.96 & 65.41 & 60.15 & 75.25 & 71.73 \\
BPaco~\cite{BPaCo}     & ResNet-50 & 74.52 & 80.00 & 73.33 & 67.50 & 80.01 & 67.28 & 72.09 & 84.21 & 64.91 & 64.66 & 75.15 & 72.14 \\
Logit Adjust~\cite{Logit}  & ResNet-50 & 78.57 & 77.22 & 79.17 & 80.00 & 81.64 & 78.84 & 73.97 & 82.46 & 66.67 & 72.18 & 76.32 & 74.10 \\
ECL~\cite{ECL}       & ResNet-50 & 77.38 & 75.00 & 80.83 & 77.50 & 80.15 & 77.46 & 77.35 & \textbf{91.48} & 71.18 & 65.41 & 80.89 & 77.35 \\
BALMS~\cite{BALMS}     & ResNet-50 & 79.76 & 78.33 & 81.67 & 80.00 & 82.40 & 80.01 & 74.34 & 81.70 & 68.17 & 72.57 & 76.44 & 74.46 \\
MisLAS~\cite{MisLAS}    & ResNet-50 & 79.77 & 76.11 & 80.83 & 84.17 & 80.80 & 79.80 & 75.75 & 84.96 & 67.17 & 74.81 & 77.44 & 75.83 \\
\midrule
\multicolumn{14}{l}{\textbf{Fine-tuning foundation model}} \\
\midrule
MONet~\cite{MONet}      & ViT-L/14 & 32.86 & 47.78 & 13.33 & 30.00 & 37.21 & 34.90 & 29.42 & 34.09 & 25.56 & 28.20 & 44.25 & 35.34 \\
DermSense~\cite{DermSense}  & ViT-B/32 & 63.33 & 58.33 & 67.50 & 66.67 & 63.38 & 63.36 & 48.40 & 52.63 & 42.86 & 50.38 & 49.95 & 49.17 \\
Decoder~\cite{Decoder}    & ViT-B/32 & 64.29 & 66.11 & 68.33 & 57.50 & 69.95 & 67.00 & 61.00 & 76.94 & 54.64 & 46.62 & 69.00 & 64.75 \\
LIFT~\cite{LIFT}        & ViT-B/32 & 81.19 & 77.22 & 84.97 & 83.33 & 82.43 & 81.81 & 77.35 & 85.71 & 70.68 & 74.81 & 78.42 & 77.88 \\
BALLAD~\cite{BALLAD}     & ViT-B/32 & 82.62 & \textbf{83.33} & 80.83 & 83.33 & 83.67 & 83.14 & 77.73 & 86.72 & 73.93 & 69.92 & 80.12 & 78.90 \\
\rowcolor{lightgreen}
\textbf{Ours}     & ViT-B/32 & \textbf{85.24} & 82.22 & \textbf{85.00} & \textbf{90.00} & \textbf{86.11} & \textbf{85.67} & \textbf{79.51} & 85.21 & \textbf{78.45} & 72.56 & \textbf{81.30} & \textbf{80.39} \\
\bottomrule
\end{tabular}
\end{table*}

\begin{table*}[!t]
\centering
\setlength{\tabcolsep}{4.5pt}
\caption{Comparison results(\%) on BCN20000 and Derm7pt. \textbf{bold} indicates the best result}
\label{tab:bcn_derm_combined}
\begin{tabular}{l l c c c c c c c c c c c c}
\toprule
\multirow{2}{*}{\textbf{Methods}} & \multirow{2}{*}{\textbf{Backbone}} & \multicolumn{6}{c}{\textbf{BCN20000}} & \multicolumn{6}{c}{\textbf{Derm7pt}} \\
\cmidrule(lr){3-8} \cmidrule(lr){9-14}
 & & \textbf{Overall} & \textbf{Many} & \textbf{Medium} & \textbf{Few} & \textbf{Precision} & \textbf{F1} & \textbf{Overall} & \textbf{Many} & \textbf{Medium} & \textbf{Few} & \textbf{Precision} & \textbf{F1} \\
\midrule
\multicolumn{14}{l}{\textbf{Training from scratch}} \\
\midrule
ERM      & ResNet-50 & 75.25 & 88.67 & 66.67 & 68.00 & 79.24 & 75.24 & 48.97 & 81.03 & 65.51 & 8.62 & 68.89 & 41.41 \\
BBN~\cite{BBN}      & ResNet-50 & 78.00 & 92.66 & 77.33 & 57.00 & 83.54 & 78.20  & 53.79 & 82.75 & 62.06 & 20.68 & 58.20 & 48.54 \\
LDAM-DRW~\cite{LDAM} & ResNet-50 & 78.50 & 90.66 & 74.00 & 67.00 & 83.48 & 78.92 & 54.48 & 75.85 & 62.06 & 29.31 & 63.71 & 52.85 \\
BPaco~\cite{BPaCo}     & ResNet-50 & 79.75 & 88.67 & 76.00 & 72.00 & 81.44 & 79.80 & 58.62 & 74.13 & 58.62 & 43.10 & 63.04 & 57.84 \\
Logit Adjust~\cite{Logit}  & ResNet-50 & 80.75 & 90.00 & 72.66 & 79.00 & 81.84 & 80.76 & 61.38 & 82.75 & 55.17 & 43.10 & 64.86 & 60.34 \\
cRT~\cite{Decoupling}  & ResNet-50 & 80.99 & 92.67 & \textbf{81.33} & 63.00 & 84.16 & 80.93 & 57.24 & 75.86 & 58.62 & 37.93 & 62.21 & 53.74 \\
BALMS~\cite{BALMS}     & ResNet-50 & 81.00 & 93.99 & 72.67 & 74.00 & 83.00 & 80.88 & 66.21 & 79.31 & 65.51 & 53.44 & 67.02 & 65.47 \\
ECL~\cite{ECL}       & ResNet-50 & 81.25 & \textbf{94.00} & \textbf{81.33} & 62.00 & 84.07 & 81.19 & 57.24 & 84.48 & 65.51 & 25.86 & 63.85 & 54.34 \\
MisLAS~\cite{MisLAS}    & ResNet-50 & 81.75 & 87.33 & \textbf{81.33} & 74.00 & 82.69 & 81.80 & 62.07 & 72.41 & 58.62 & 53.44 & 64.08 & 62.01 \\
\midrule
\multicolumn{14}{l}{\textbf{Fine-tuning foundation model}} \\
\midrule
MONet~\cite{MONet}      & ViT-L/14 & 27.75 & 34.67 & 26.67 & 19.00 & 40.50 & 32.93 & 41.38 & 62.07 & 6.90 & 37.93 & 44.28 & 42.78 \\
DermSense~\cite{DermSense}  & ViT-B/32 & 54.75 & 64.00 & 50.67 & 47.00 & 57.60 & 56.14 & 53.79 & 67.24 &  68.96 &  32.75 & 54.58 & 54.18 \\
Decoder~\cite{Decoder}    & ViT-B/32 & 66.50 & 82.67 & 62.67 & 48.00 & 72.71 & 69.47 & 52.41 & 81.03 &  65.51 &  17.24 & 68.31 & 59.31 \\
LIFT~\cite{LIFT}        & ViT-B/32 & 81.25 & 88.00 & 79.33 & 74.00 & 83.51 & 82.37 & 62.06 & 82.75 & 55.17 & 44.82 & 67.64 & 64.73 \\
BALLAD~\cite{BALLAD}     & ViT-B/32 & 81.75 & 88.67 & \textbf{81.33} & 72.00 & 83.82 & 82.77 & 60.00 & \textbf{86.20} & 65.51 & 31.03 & 65.70 & 62.72 \\
\rowcolor{lightgreen}
\textbf{Ours}     & ViT-B/32 & \textbf{83.00} & 86.67 & 80.67 & \textbf{81.00} & \textbf{84.18} & \textbf{83.59} & \textbf{75.17} & 81.03 & \textbf{75.86} & \textbf{68.96} & \textbf{75.76} & \textbf{75.46} \\
\bottomrule
\end{tabular}
\end{table*}

\subsection{Implementation Details}
\label{subsec:impl}

All experiments are implemented using PyTorch \cite{pytorch} with an AdamW optimizer on a Tesla A10 GPU. 
We use the CLIP \cite{CLIP} model with ViT-B/32 backbone. Images are resized to $224\times224$ and normalized, with random horizontal and vertical flips as an augmentation for training. 
We adopt a two-stage training strategy. In Stage I, we freeze the vision encoder and train the text encoder for 30 epochs with an initialized learning rate of 2e-5. In Stage II, we freeze the optimized text encoder and train the vision encoder for 40 epochs with an initialization of 1e-5. Both stages trains with the batch size of 128, weight decay of 1e-4, a cosine scheduler, and 5 warm-up epochs.
Besides, we set $\lambda_1$ for hierarchy loss as $1.0$, $\lambda_2$ for prototype alignment as $1.0$, $\lambda_3$ for structure consistency as $0.1$, $\phi$ as $0.1$, $\beta$ as $2.0$ for scaling, and $r$ as $0.5$ for smoothness. 

\subsection{Baselines}
\label{subsec:baselines}

In our study, we compare against the following baselines: (1) Training from scratch methods with ResNet-50 \cite{resnet} include standard long-tailed learning approaches: Empirical risk minimization (ERM), LDAM-DRW \cite{LDAM}, BBN \cite{BBN}, cRT \cite{Decoupling}, Logit Adjust. \cite{Logit}, BALMS \cite{BALMS}, and MiSLAS \cite{MisLAS}. Among them, BPaco \cite{BPaCo} and ECL \cite{ECL} are specifically designed for skin lesion classification. 
(2) Fine-tuning the foundation model includes MONet \cite{MONet}, DermSense \cite{DermSense}, Decoder \cite{Decoder}, LIFT \cite{LIFT}, and BALLAD \cite{BALLAD}. Among these, MONet and DermSense are tailored for skin lesion classification.

\subsection{Comparison Results}
\label{subsec:com}

The experimental results on HAM10000, ISIC-2019, BCN20000, and Derm7pt, shown in Table \ref{tab:isic_combined} and \ref{tab:bcn_derm_combined}, indicate clear differences between the evaluated methods. 
For training-from-scratch approaches, standard long-tailed learning methods achieve moderate accuracy, reflecting the difficulty of handling skin tasks. 
Domain-specific approaches for skin lesions, e.g., ECL improves performance compared to general long-tailed methods, but single-modality is insufficient to adequately capture the skin's complex information.

For fine-tuning foundation models, our method explicitly addresses the domain gap between pre-trained models and skin lesion datasets. In comparison, Decoder and LIFT either discard textual information or rely solely on text initialization, limiting their ability to exploit the rich semantic guidance from the text modality. On the other hand, approaches like MONet, DermSense, and BALLAD do not deeply consider the domain gap, resulting in suboptimal text representations that weaken cross-modal interactions. By separating the optimization of text and vision encoders, our method allows the textual features to provide reliable anchors for visual learning, enabling the vision encoder to capture subtle lesion patterns guided by textual semantics, leading to more reliable predictions.

Overall, these comparisons highlight that aligning textual and visual representations is crucial for long-tailed skin lesion classification. Our two-stage training strategy bridges the domain gap and guides the vision encoder with optimized textual features, producing more reliable predictions.

\subsection{Ablation Study}
\label{sec:ablation}

\begin{table*}[!t]
\centering
\scriptsize
\setlength{\tabcolsep}{3pt}
\renewcommand{\arraystretch}{1.08} 
\caption{Ablation study on HAM10000. The checkmark indicates that the corresponding component is enabled}
\label{tab:ablation_main}
\resizebox{\textwidth}{!}{
\begin{tabular}{cccccccccccccccc}
\toprule
\multicolumn{2}{c}{\textbf{Stage I}} 
& \multicolumn{5}{c}{\textbf{Stage II}} 
& \multicolumn{6}{c}{\textbf{Performance}} 
& \multicolumn{3}{c}{\textbf{Analysis}} \\
\cmidrule(lr){1-2} \cmidrule(lr){3-7} \cmidrule(lr){8-13} \cmidrule(lr){14-16}
$\mathcal{L}_{\text{CLIP}}$ & $\mathcal{L}_{\text{hierarchy}}$
& $\mathcal{L}_{\text{CLIP}}$ & $\mathcal{L}_{\text{proto}}$ & $w_{\text{proto}}$ & $\mathcal{L}_{\text{struct}}$ & $w_{\text{struct}}$
& \textbf{All} & \textbf{Many} & \textbf{Med.} & \textbf{Few} & \textbf{Pre.} & \textbf{F1}
& \textbf{WR$\downarrow$} & $\boldsymbol{\operatorname{Tr}(\Sigma_B^{\text{text}})}\uparrow$ & \textbf{Align$\uparrow$} \\
\midrule
\checkmark &  &  &  &  &  &  & 72.38 & 63.33 & 71.67 & 86.67 & 72.79 & 72.59 & 1056.74 & 79.03 & 15.52 \\
\checkmark & \checkmark &  &  &  &  &  & 71.43 & 62.22 & 70.83 & 85.83 & 71.66 & 71.55 & 1056.74 & \textbf{88.23} & 16.04 \\
\checkmark & \checkmark & \checkmark &  &  &  & 
& 82.62 & 80.56 & 85.83 & 82.50 & 83.80 & 83.21 & 66.68 & \textbf{88.23} & 51.39 \\
\checkmark & \checkmark & \checkmark & \checkmark &  &  &  & 84.29 & 81.67 & 86.67 & 85.83 & 85.00 & 84.64 & 113.99 & \textbf{88.23} & 12.37 \\
\checkmark & \checkmark & \checkmark & \checkmark & \checkmark &  &  & 84.05 & 82.22 & 85.83 & 85.00 & 85.50 & 84.77 & 57.27 & \textbf{88.23} & 60.96 \\
\checkmark & \checkmark & \checkmark & \checkmark & \checkmark & \checkmark &  & 84.52 & \textbf{83.89} & \textbf{90.83} & 79.17 & 85.90 & 85.20 & 53.44 & \textbf{88.23} & \textbf{62.04} \\
\checkmark & \checkmark & \checkmark & \checkmark & \checkmark & \checkmark & \checkmark & \textbf{85.24} & 82.22 & 85.00 & \textbf{90.00} & \textbf{86.11} & \textbf{85.67} & \textbf{48.53} & \textbf{88.23} & 53.88 \\
\bottomrule
\end{tabular}}
\end{table*}

To validate the contribution of each component in DTA, we perform an ablation study on the HAM10000 dataset. Table~\ref{tab:ablation_main} summarizes the quantitative results under different configurations, including zero-shot CLIP, full fine-tuning, and incremental integration of our proposed modules: Stage I (textual training), hierarchical loss, Stage II (visual adaptation), prototype alignment loss, and structure-consistency loss.

In the first stage, the goal is to learn strong textual embeddings. From the between-class scatter trace ($\operatorname{Tr}(\Sigma_B^{\text{text}})$), it is evident that the text encoder captures meaningful class separations. Introducing the hierarchy loss slightly reduces precision but further enhances the separation among textual embeddings. The visual features remain unchanged, indicating that textual supervision alone is insufficient to produce discriminative visual representations.
In the second stage, the visual encoder is adapted using the textual anchors. It improves the alignment between visual prototypes and their corresponding textual embeddings. Incorporating the prototype and structure-consistency losses further refines cross-modal alignment and relational consistency, resulting in good performance.  
This ablation study shows that each module contributes positively: Stage I with hierarchy loss provides structured textual anchors, Stage II aligns visual features, and the prototype and structure-consistency losses refine cross-modal and relational consistency, effectively balancing textual semantics and visual discriminability in the long-tailed skin lesion classification task.

\begin{figure}[!t]
  \centering
  \includegraphics[width=\columnwidth]{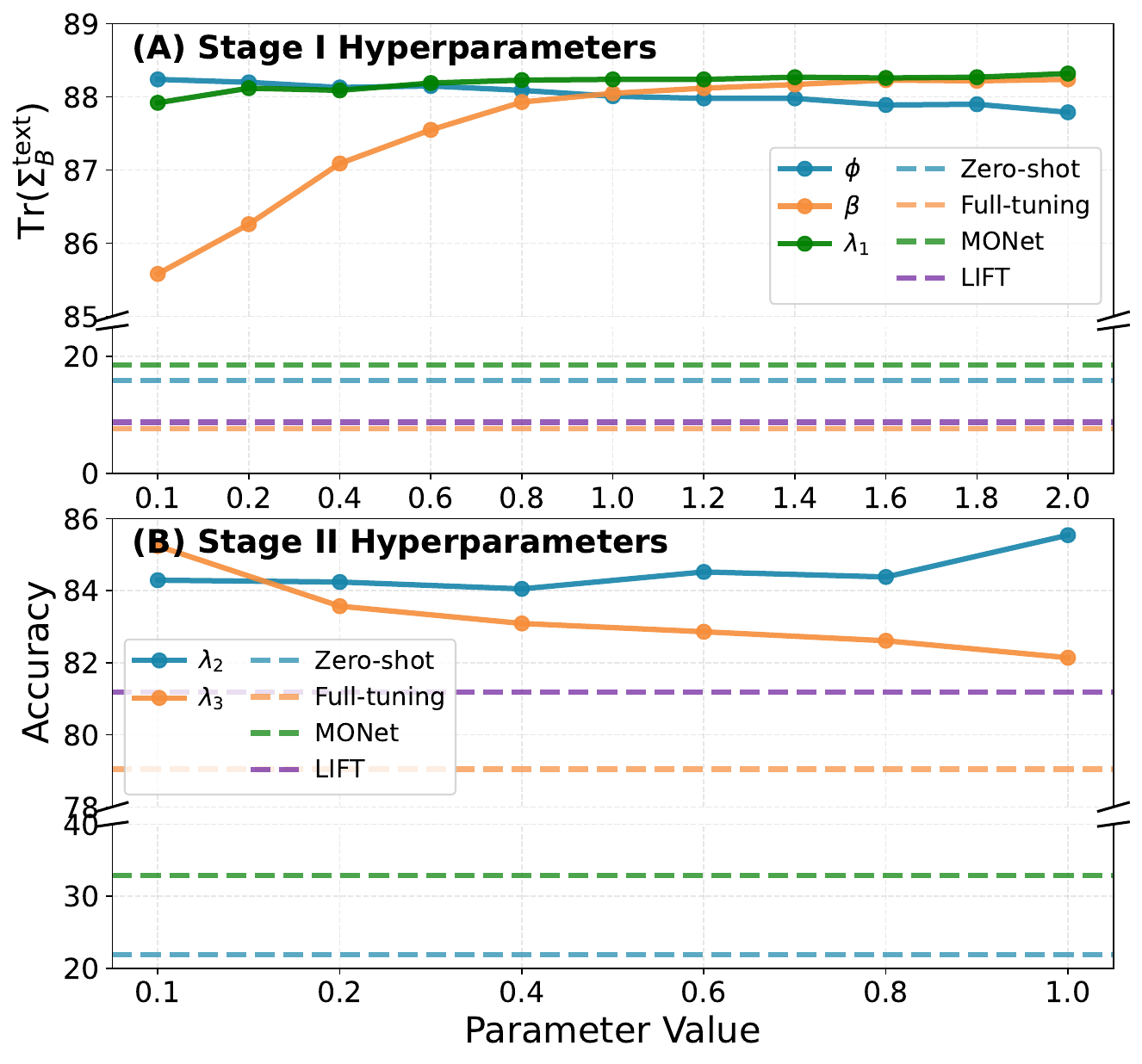} 
  \caption{Hyper-parameter sensitivity analysis on HAM10000. 
  (A) Effects of $\phi$, $\beta$, and $\lambda_1$ on $\mathrm{Tr}(\Sigma_B^{\mathrm{text}})$. 
  (B) Effects of $\lambda_2$ and $\lambda_3$ on accuracy.}
  \label{fig:hyter_param}
\end{figure}

\subsection{Hyper-parameter Sensitivity Analysis}
\label{sec:hyter}

We further analyze the sensitivity of key hyper-parameters on HAM10000, as shown in Figure~\ref{fig:hyter_param}. 
For Stage I, we study $\phi$, $\beta$, and $\lambda_1$ using $\operatorname{Tr}(\Sigma_B^{\mathrm{text}})$, where larger values indicate better separation of class-wise textual embeddings. 
For Stage II, we evaluate $\lambda_2$ and $\lambda_3$ using classification accuracy. 
Representative baselines, including zero-shot CLIP, full-tuning, MONet, and LIFT, are also shown for reference.

As shown in Figure~\ref{fig:hyter_param}(A), Stage I is robust to different hyper-parameter settings, and all configurations achieve much larger $\operatorname{Tr}(\Sigma_B^{\mathrm{text}})$ than the baselines. 
It indicates that hierarchy-aware semantic reconstruction consistently improves textual separability. 
Among the parameters, $\beta$ is relatively more sensitive, with larger values leading to better separation, while increasing $\phi$ slightly reduces the metric. 
The stable performance under different $\lambda_1$ values further supports the robustness of the hierarchy-aware regularization.
Figure~\ref{fig:hyter_param}(B) shows that ours consistently outperforms zero-shot CLIP and MONet under different $\lambda_2$ and $\lambda_3$ settings, and remains competitive with full-tuning and LIFT. 
Increasing $\lambda_2$ generally improves accuracy, confirming the importance of prototype alignment. 
In contrast, larger $\lambda_3$ gradually degrades performance, suggesting that overly strong structure-consistency regularization may over-constrain visual adaptation.

\begin{figure}[t]
  \centering
  \includegraphics[width=\columnwidth]{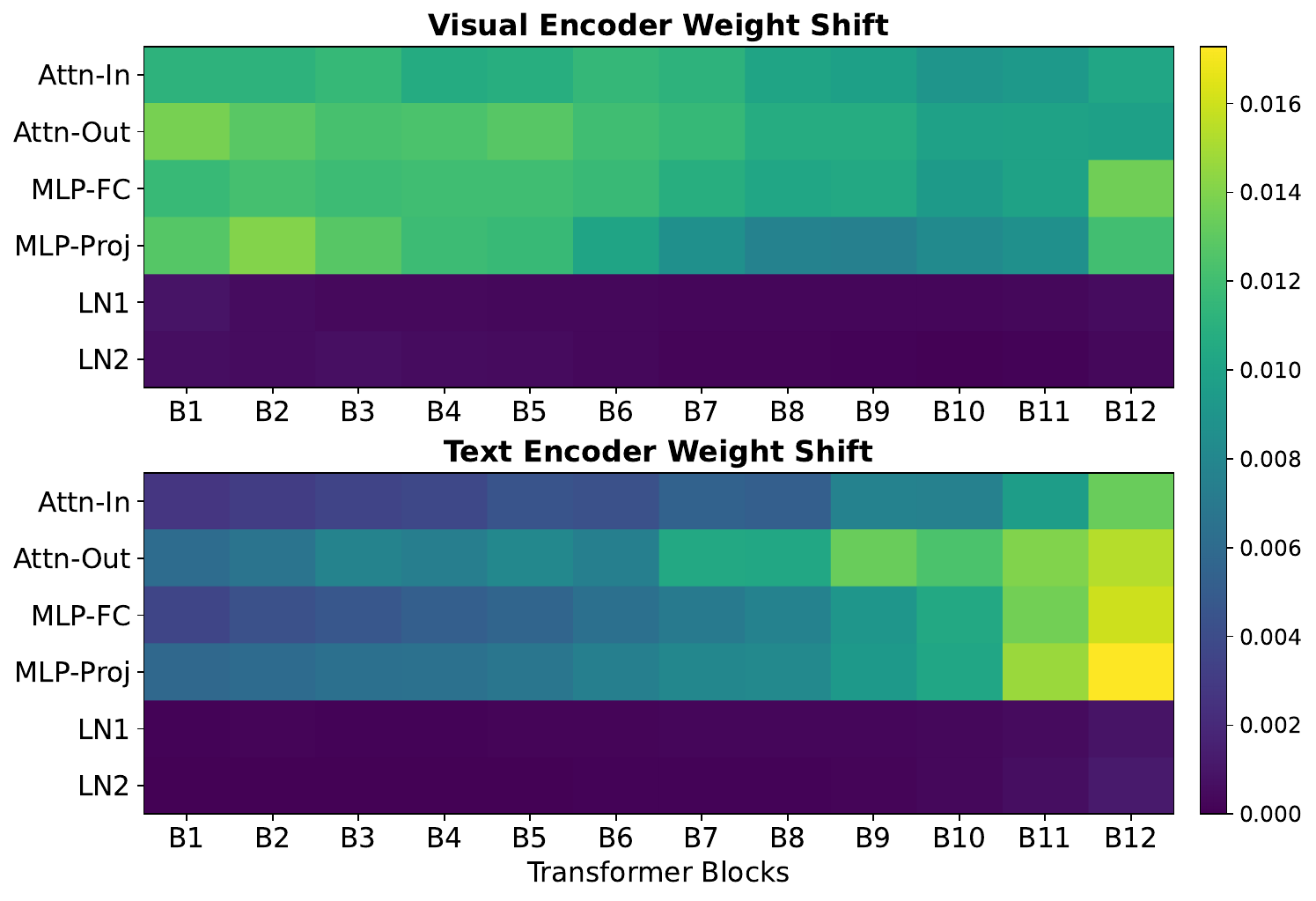} 
  \caption{Parameter Update Magnitude (PUM) heatmaps of visual and text encoder sub-modules on HAM10000.}
  \label{fig:weight_shift}
\end{figure}

\subsection{Lightweight Adaptation}
\label{sec:Light}

Considering the computational cost of full-parameter tuning, we investigate whether our method can achieve efficient adaptation with fewer trainable parameters. 
To this end, we analyze how parameters change after training and use this observation to guide lightweight design.
Specifically, $\mathbf{W}$ and $\mathbf{W}^{*}$ denote the corresponding parameters of zero-shot CLIP and our model, respectively.
We define the Parameter Update Magnitude (PUM) as
$\mathrm{PUM} = \frac{\|\mathbf{W}^{*} - \mathbf{W}\|_2}{\|\mathbf{W}\|_2}.$
We compute PUM for each sub-module and visualize the averaged values as heatmaps in Figure~\ref{fig:weight_shift}, where larger values indicate stronger parameter updates.
We observe distinct update patterns in the two encoders. 
Larger PUM in the text encoder mainly appear in deeper transformer blocks, while the visual encoder shows broader updates across blocks.
For both encoders, attention- and MLP-related sub-modules exhibit more evident changes, whereas LayerNorm layers remain relatively stable. 

Based on these observations, we construct two lightweight variants in Table~\ref{tab:lightweight}. 
Ours-Partial updates attention and MLP layers in the last two text blocks and all visual blocks, while Ours-Minimal further restricts visual updates to the last four blocks. 
Ours-Partial achieves competitive performance with fewer trainable parameters than baselines. 
In contrast, Ours-Minimal further reduces parameter cost but shows a clear performance drop, suggesting that overly restrictive visual adaptation limits representation learning. 
Results highlight that moderate parameter reduction provides a better trade-off, while overly restricting visual adaptation may compromise performance.

\begin{table}[t]
\centering
\small
\setlength{\tabcolsep}{4pt}
\caption{Lightweight variants on HAM10000. DermSense reports one-stage parameters, while others report two-stage}
\label{tab:lightweight}
\begin{tabular}{lcccc}
\toprule
\textbf{Method} & \textbf{Params (M)} & \textbf{Reduction} & \textbf{Accuracy} & \textbf{F1} \\
\midrule
DermSense & 2.36 & / & 63.33 & 63.36 \\
BALLAD & 151.28 + 0.26 & / & 82.62 & 83.14 \\
\midrule
\textbf{Ours} & 38.09 + 87.85 & / & 85.24 & 85.67 \\
Ours-\textbf{Partial} & 6.56 + 57.01 & $\downarrow$ 49.5\% & 84.05 & 84.47 \\
Ours-\textbf{Minimal} & 6.56 + 19.26 & $\downarrow$ 79.5\% & 80.83 & 81.12 \\
\bottomrule
\end{tabular}
\end{table}

\begin{figure}[t]
  \centering
  \includegraphics[width=\columnwidth]{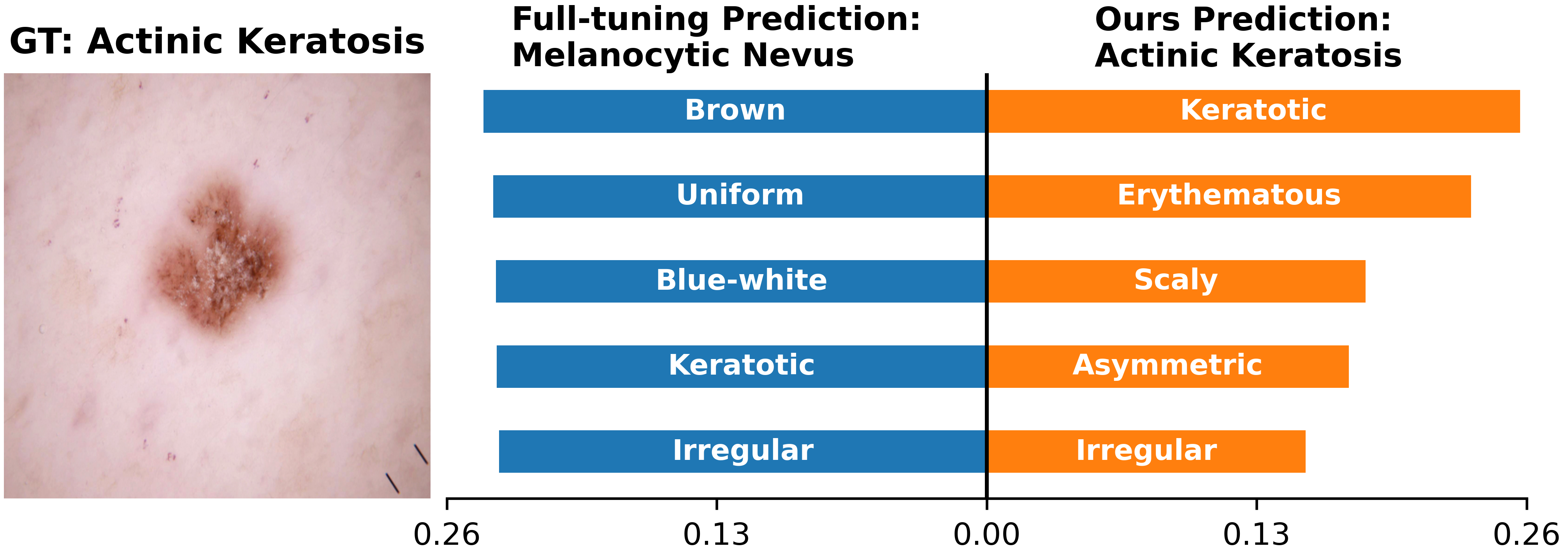}
  \includegraphics[width=\columnwidth]{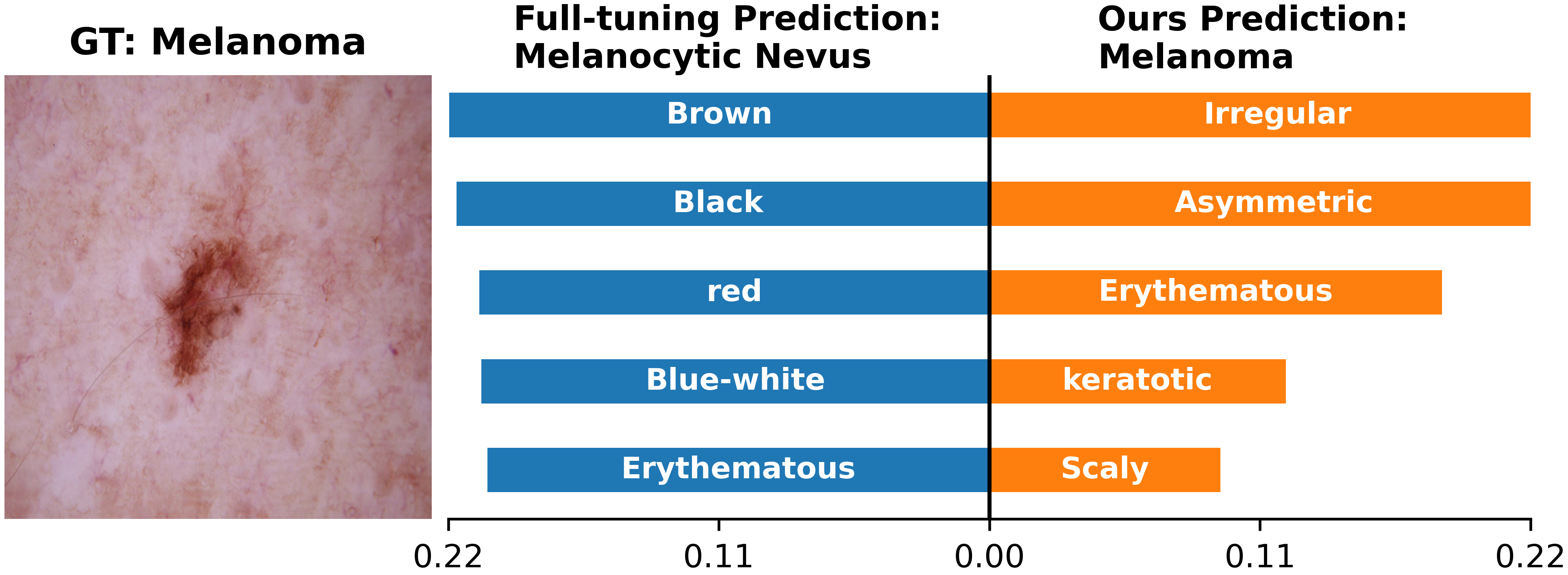}
  \caption{Interpretability examples with dermatological concepts.}
  \label{fig:interpretability}
\end{figure}

\subsection{Interpretability}
\label{sec:interpretability}
To further understand the prediction behavior of our method, we provide concept-level interpretability examples in Figure~\ref{fig:interpretability}. 
Specifically, we construct a dermatological concept set containing common clinical descriptors, such as color, shape, texture, and structural patterns. 
For each image, we compute the cosine similarity between its visual embedding and a set of dermatological concept embeddings, and select the top-5 concepts with the highest scores. 
Full-tuning tends to rely more on generic appearance-related cues, which may lead to confusion between visually similar classes. 
By contrast, our method is supported by concepts that are more closely related to the dermatological characteristics of the target lesion. 
For the minority-class Actinic Keratosis image , this difference enables our method to avoid the misclassification made by full-tuning. 
For the malignant MEL image, ours assigns higher importance to diagnostically meaningful concepts such as Irregular and Asymmetric, whereas full-tuning confuses it with a benign class. 
These results suggest that our method provides concept-level evidence that is more consistent with clinical understanding.

\section{Conclusion}

This paper investigated long-tailed skin lesion classification from a vision-language perspective and showed that directly adapting CLIP remains suboptimal due to the domain gap in the visual space and the degradation of textual semantics under joint fine-tuning. To address this issue, we proposed a decoupled two-stage framework that first reconstructs structured textual anchors and then aligns visual features to them. Experiment results demonstrated consistent improvements over both long-tailed and vision-language baselines, preserving structured textual semantics for reliable vision-language adaptation for long-tailed skin classification.

\section*{REFERENCES}
\bibliographystyle{IEEEtranTMI} 
\bibliography{ref}

@inproceedings{BBN,
  author={B. Zhou and Q. Cui and X.-S. Wei and Z.-M. Chen},
  title={Bilateral-branch network with cumulative learning for long-tailed visual recognition},
  booktitle={Proc. IEEE Conf. Comput. Vis. Pattern Recognit. (CVPR)},
  pages={9719--9728},
  month={Jun.},
  year={2020}
}

@inproceedings{MisLAS,
  author={Z. Zhong and J. Cui and S. Liu and J. Jia},
  title={Improving calibration for long-tailed recognition},
  booktitle={Proc. IEEE Conf. Comput. Vis. Pattern Recognit. (CVPR)},
  pages={16489--16498},
  month={Jun.},
  year={2021}
}

@inproceedings{LDAM,
  author    = {K. Cao and C. Wei and A. Gaidon and N. Arechiga and T. Ma},
  title     = {Learning imbalanced datasets with label-distribution-aware margin loss},
  booktitle = {Proc. Adv. Neural Inf. Process. Syst.},
  volume    = {32},
  year      = {2019}
}

@inproceedings{BALMS,
  author    = {J. Ren and C. Yu and S. Sheng and X. Ma and H. Zhao and S. Yi and H. Li},
  title     = {Balanced meta-softmax for long-tailed visual recognition},
  booktitle = {Proc. Adv. Neural Inf. Process. Syst.},
  volume = {33},
  pages = {4175--4186},
  year      = {2020}
}

@inproceedings{Decoupling,
  author={B. Kang and S. Xie and M. Rohrbach and Z. Yan and A. Gordo and J. Feng and Y. Kalantidis},
  title={Decoupling representation and classifier for long-tailed recognition},
  booktitle={Proc. 8th Int. Conf. Learn. Represent.},
  month={Apr.},
  year={2020}
}

@inproceedings{pytorch,
  author={A. Paszke and S. Gross and F. Massa and A. Lerer and J. Bradbury and G. Chanan and T. Killeen and Z. Lin and N. Gimelshein and L. Antiga and et al.},
  title={PyTorch: An imperative style, high-performance deep learning library},
  booktitle={Proc. Adv. Neural Inf. Process. Syst.},
  volume = {32},
  year={2019}
}

@inproceedings{resnet,
  author={K. He and X. Zhang and S. Ren and J. Sun},
  title={Deep residual learning for image recognition},
  booktitle={Proc. IEEE Conf. Comput. Vis. Pattern Recognit. (CVPR)},
  month = {Jun.},
  pages={770--778},
  year={2016}
}

@inproceedings{ISIC-1,
  author={N. C. F. Codella and D. A. Gutman and M. E. Celebi and B. Helba and M. A. Marchetti and S. W. Dusza and A. Kalloo and K. Liopyris and N. K. Mishra and H. Kittler and A. Halpern},
  title={Skin lesion analysis toward melanoma detection: A challenge at the 2017 international symposium on biomedical imaging},
  booktitle={Proc. 15th IEEE Int. Symp. Biomed. Imag. (ISBI)},
  pages={168--172},
  year={2018}
}

@article{ISIC-2,
  author={P. Tschandl and C. Rosendahl and H. Kittler},
  title={The {HAM10000} dataset, a large collection of multi-source dermatoscopic images of common pigmented skin lesions},
  journal={Sci. Data},
  volume={5},
  number={1},
  pages={1--9},
  month={Aug.},
  year={2018}
}

@article{ISIC2019,
  author={C. Hernández-Pérez and M. Combalia and S. Podlipnik and N. C. F. Codella and V. Rotemberg and A. C. Halpern and O. Reiter and C. Carrera and A. Barreiro and B. Helba and et al.},
  title={{BCN20000}: Dermoscopic lesions in the wild},
  journal={Sci. Data},
  volume={11},
  number={1},
  month={Jun.},
  year={2024}
}

@inproceedings{CLIP,
  author={A. Radford and J. W. Kim and C. Hallacy and A. Ramesh and G. Goh and S. Agarwal and G. Sastry and A. Askell and P. Mishkin and J. Clark and G. Krueger and I. Sutskever},
  title={Learning transferable visual models from natural language supervision},
  booktitle={Proc. Int. Conf. Mach. Learn.,},
  volume = {139},
  pages={8748--8763},
  month={Jul.},
  year={2021}
}

@inproceedings{Logit,
  author={A. K. Menon and S. Jayasumana and A. S. Rawat and H. Jain and A. Veit and S. Kumar},
  title={Long-tail learning via logit adjustment},
  booktitle={Proc. 9th Int. Conf. Learn. Represent.},
  month={May.},
  year={2021}
}

@inproceedings{BPaCo,
  author={Z. Cai and T. Wei and L. Lin and H. Chen and X. Tang},
  title={Balanced parametric contrastive learning for long-tailed medical image classification},
  booktitle={Proc. Int. Conf. Med. Image Comput. Comput.-Assist. Intervent.},
  pages={383--393},
  publisher={Springer Nature Switzerland},
  address={Cham},
  year={2024}
}

@inproceedings{ECL,
  author={Y. Zhang and J. Chen and K. Wang and F. Xie},
  title={Class-enhancement contrastive learning for long-tailed skin lesion classification},
  booktitle={Proc. Int. Conf. Med. Image Comput. Comput.-Assist. Intervent.},
  pages={244--254},
  year={2023}
}

@article{MONet,
  author={C. Kim and S. U. Gadgil and A. J. DeGrave and J. A. Omiye and Z. R. Cai and R. Daneshjou and S.-I. Lee},
  title={Transparent medical image AI via an image--text foundation model grounded in medical literature},
  journal={Nat. Med.},
  volume={30},
  number={4},
  pages={1154--1165},
  year={2024}
}

@article{DermSense,
  author={Y. Pan},
  title={Injecting visual prototypes into CLIP-driven long-tailed skin lesion classification},
  journal={Appl. Comput. Eng.},
  volume={146},
  pages={157--166},
  year={2025}
}

@article{Decoder,
  author={Y. Wang and Z. Yu and J. Wang and Q. Heng and H. Chen and W. Ye and R. Xie and X. Xie and S. Zhang},
  title={Exploring vision-language models for imbalanced learning},
  journal={Int. J. Comput. Vis.},
  volume={132},
  number={1},
  pages={224--237},
  year={2024}
}

@inproceedings{LIFT,
  author={J.-X. Shi and T. Wei and Z. Zhou and J.-J. Shao and X.-Y. Han and Y. Li},
  title={Long-tail learning with foundation model: Heavy fine-tuning hurts},
  booktitle={Proc. 41th Int. Conf. Mach. Learn.},
  pages={45014--45039},
  volume = 	 {235},
  month = 	 {Jul.},
  year={2024}
}

@article{BALLAD,
  author={T. Ma and S. Geng and M. Wang and J. Shao and J. Lu and H. Li and P. Gao and Y. Qiao},
  title={A simple long-tailed recognition baseline via vision-language model},
  year={2021},
  journal={arXiv:2111.14745},
}

@article{siegel2023cancer,
  author={R. L. Siegel and K. D. Miller and N. S. Wagle and A. Jemal},
  title={Cancer statistics, 2023},
  journal={CA Cancer J. Clin.},
  volume={73},
  number={1},
  pages={17--48},
  year={2023}
}

@article{esteva2017dermatologist,
  author={A. Esteva and B. Kuprel and R. A. Novoa and J. Ko and S. M. Swetter and H. M. Blau and S. Thrun},
  title={Dermatologist-level classification of skin cancer with deep neural networks},
  journal={Nature},
  volume={542},
  number={7639},
  pages={115--118},
  year={2017}
}

@inproceedings{m2m,
  author={J. Kim and J. Jeong and J. Shin},
  title={M2m: Imbalanced classification via major-to-minor translation},
  booktitle={Proc. IEEE Conf. Comput. Vis. Pattern Recognit. (CVPR)},
  pages={13896--13905},
  month = {June},
  year={2020}
}

@inproceedings{RIDE,
  author={X. Wang and L. Lian and Z. Miao and Z. Liu and S. Yu},
  title={Long-tailed recognition by routing diverse distribution-aware experts},
  booktitle={Proc. 9th Int. Conf. Learn. Represent.},
  month     = {May.},
  year={2021}
}

@inproceedings{Remix,
  author={H.-P. Chou and S.-C. Chang and J.-Y. Pan and W. Wei and D.-C. Juan},
  title={Remix: Rebalanced mixup},
  booktitle={Proc. Eur. Conf. Comput. Vis. Workshop},
  pages={95--110},
  month     = {Aug.},
  year={2020}
}

@inproceedings{OTmix,
  author={J. Gao and H. Zhao and Z. Li and D. Guo},
  title={Enhancing minority classes by mixing: An adaptive optimal transport approach for long-tailed classification},
  booktitle={Proc. Adv. Neural Inf. Process. Syst.},
  pages = {60329--60348},
  volume = {36},
  year = {2023}
}

@inproceedings{guo2022_reweighting,
  author={D. Guo and Z. Li and M. Zheng and H. Zhao and M. Zhou and H. Zha},
  title={Learning to re-weight examples with optimal transport for imbalanced classification},
  booktitle={Proc. Adv. Neural Inf. Process. Syst.},
  pages = {25517--25530},
  volume = {35},
  year = {2022}
}

@article{Meta-weight-net,
  author={J. Shu and Q. Xie and L. Yi and Q. Zhao and S. Zhou and Z. Xu and D. Meng},
  title={Meta-weight-net: Learning an explicit mapping for sample weighting},
  journal={Proc. Adv. Neural Inf. Process. Syst.},
  volume={32},
  year={2019}
}

@article{under1,
  author={M. Buda and A. Maki and M. A. Mazurowski},
  title={A systematic study of the class imbalance problem in convolutional neural networks},
  journal={Neural Netw.},
  volume = {106},
  pages = {249-259},
  month = {Oct.},
  year = {2018},
}

@article{under2,
  author={H. Guo and Y. Li and J. Shang and M. Gu and Y. Huang and B. Gong},
  title={Learning from class-imbalanced data: Review of methods and applications},
  journal={Expert Syst. Appl.},
  volume = {73},
  pages = {220-239},
  month = {May.},
  year = {2017},
}

@inproceedings{oversample3,
  author={X. Hu and Y. Jiang and K. Tang and J. Chen and C. Miao and H. Zhang},
  title={Learning to segment the tail},
  booktitle={Proc. IEEE Conf. Comput. Vis. Pattern Recognit. (CVPR)},
  month = {Jun.},
  pages = {14045--14054},
  year={2020}
}

@inproceedings{oversample4,
  author={J. Peng and X. Bu and M. Sun and Z. Zhang and T. Tan and J. Yan},
  title={Large-scale object detection in the wild from imbalanced multi-labels},
  booktitle={Proc. IEEE Conf. Comput. Vis. Pattern Recognit. (CVPR)},
  pages={9709--9718},
  month = {Jun.},
  year={2020}
}

@inproceedings{OLTR,
  author={Z. Liu and Z. Miao and X. Zhan and J. Wang and B. Gong and S. X. Yu},
  title={Large-scale long-tailed recognition in an open world},
  booktitle={Proc. IEEE Conf. Comput. Vis. Pattern Recognit. (CVPR)},
  pages={2537--2546},
  month = {Jun.},
  year={2019}
}

@inproceedings{TSC,
  author={T. Li and P. Cao and Y. Yuan and L. Fan and Y. Yang and R. Feris and P. Indyk and D. Katabi},
  title={Targeted supervised contrastive learning for long-tailed recognition},
  booktitle={Proc. IEEE Conf. Comput. Vis. Pattern Recognit. (CVPR)},
  month     = {Jun.},
  year      = {2022},
  pages     = {6918-6928}
}

@inproceedings{HCL,
  author={P. Wang and K. Han and X.-S. Wei and L. Zhang and L. Wang},
  title={Contrastive learning based hybrid networks for long-tailed image classification},
  booktitle={Proc. IEEE Conf. Comput. Vis. Pattern Recognit. (CVPR)},
  month     = {Jun.},
  year      = {2021},
  pages     = {943-952}
}

@inproceedings{Paco,
  author={J. Cui and Z. Zhong and S. Liu and B. Yu and J. Jia},
  title={Parametric contrastive learning},
  booktitle={Proc. IEEE/CVF Int. Conf. Comput. Vis. (ICCV)},
  month     = {Oct.},
  year      = {2021},
  pages     = {715-724}
}

@article{99,
  author={H. Zunair and A. Ben Hamza},
  title={Melanoma detection using adversarial training and deep transfer learning},
  journal={Phys. Med. Biol.},
  volume={65},
  number={13},
  pages={135005},
  month = {Jul.},
  year={2020}
}

@article{100,
  author={Z. Qin and Z. Liu and P. Zhu and Y. Xue},
  title={A {GAN}-based image synthesis method for skin lesion classification},
  journal={Comput. Methods Programs Biomed.},
  volume={195},
  pages={105568},
  month = {Oct.},
  year={2020}
}

@article{104,
  author={S. Shen and et al.},
  title={A low-cost high-performance data augmentation for deep learning-based skin lesion classification},
  journal={BME Front.},
  volume = {2022},
  pages = {9765307},
  year={2022}
}

@article{105,
  author={E. Rezk and M. Eltorki and W. El-Dakhakhni},
  title={Improving skin color diversity in cancer detection: Deep learning approach},
  journal={JMIR Dermatol.},
  volume={5},
  number={3},
  pages={e39143},
  month={Aug},
  year={2022},
}

@article{111,
  author={A. Eskandari and M. Sharbatdar},
  title={Efficient diagnosis of psoriasis and lichen planus cutaneous diseases using deep learning approach},
  journal={Sci. Rep.},
  volume={14},
  number={1},
  pages={9715},
  year={2024}
}

@inproceedings{ISIO,
  author={S. Li and Y. Lin and H. Chen and K.-T. Cheng},
  title={Iterative online image synthesis via diffusion model for imbalanced classification},
  booktitle={Proc. Int. Conf. Med. Image Comput. Comput.-Assist. Intervent.},
  pages={371--381},
  month={Oct},
  year={2024}
}

@article{109,
  author={Y. Zhou and C. Koyuncu and C. Lu and R. Grobholz and I. Katz and A. Madabhushi and A. Janowczyk},
  title={Multi-site cross-organ calibrated deep learning ({MuSClD}): Automated diagnosis of non-melanoma skin cancer},
  journal={Med. Image Anal.},
  volume={84},
  pages={102702},
  month={Feb.},
  year={2023}
}

@article{121,
  author={S. I. Hussain and E. Toscano},
  title={Enhancing recognition and categorization of skin lesions with tailored deep convolutional networks and robust data augmentation techniques},
  journal={Mathematics},
  volume={13},
  number={9},
  month={Apr.},
  year={2025}
}

@article{85,
  author={L. Tan and H. Wu and J. Xia and Y. Liang and J. Zhu},
  title={Skin lesion recognition via global-local attention and dual-branch input network},
  journal={Eng. Appl. Artif. Intell.},
  volume={127},
  pages={107385},
  month={Jan.},
  year={2024}
}

@article{88,
  author={X. Zhang and Y. Liu and G. Ouyang and W. Chen and A. Xu and T. Hara and X. Zhou and D. Wu},
  title={DermViT: Diagnosis-guided vision transformer for robust and efficient skin lesion classification},
  journal={Bioengineering},
  volume={12},
  number={4},
  year={2025}
}

@article{93,
  author={L. Wang and L. Zhang and X. Shu and Z. Yi},
  title={Intra-class consistency and inter-class discrimination feature learning for automatic skin lesion classification},
  journal={Med. Image Anal.},
  volume={85},
  pages={102746},
  month = {Apr},
  year={2023}
}

@article{95,
  author={S. Vachmanus and T. Noraset and W. Piyanonpong and T. Rattananukrom and S. Tuarob},
  title={DeepMetaForge: A deep vision-transformer metadata-fusion network for automatic skin lesion classification},
  journal={IEEE Access},
  volume={11},
  pages={145467--145484},
  year={2023}
}

@article{118,
  author={T. M. Alam and K. Shaukat and W. A. Khan and I. A. Hameed and L. A. Almuqren and M. A. Raza and M. Aslam and S. Luo},
  title={An efficient deep learning-based skin cancer classifier for an imbalanced dataset},
  journal={Diagnostics},
  volume={12},
  number={9},
  year={2022}
}

@article{119,
  author={Y. Nie and P. Sommella and M. Carratù and M. O'Nils and J. Lundgren},
  title={A deep {CNN} transformer hybrid model for skin lesion classification of dermoscopic images using focal loss},
  journal={Diagnostics},
  volume={13},
  number={1},
  year={2023}
}

@inproceedings{BIIGMA-Net,
  author={D. Roy and S. Dutta and S. Bose and F. Schwenker and R. Sarkar},
  title={Background-invariant independence-guided multi-head attention network for skin lesion classification},
  booktitle={Proc. Int. Conf. Med. Image Comput. Comput.-Assist. Intervent.},
  pages={34--44},
  year={2026}
}

@article{125,
  author={K. M. Selvaraj and S. Gnanagurusubbiah and R. R. R. Roy and S. Balu and et al.},
  title={Enhancing skin lesion classification with advanced deep learning ensemble models: A path towards accurate medical diagnostics},
  journal={Curr. Probl. Cancer},
  volume={49},
  pages={101077},
  month={Apr},
  year={2024}
}

@article{82,
  author={S. Qian and K. Ren and W. Zhang and H. Ning},
  title={Skin lesion classification using {CNN}s with grouping of multi-scale attention and class-specific loss weighting},
  journal={Comput. Methods Programs Biomed.},
  volume={226},
  pages={107166},
  month={Nov.},
  year={2022}
}

@article{83,
  author={Z. Hu and W. Mei and H. Chen and W. Hou},
  title={Multi-scale feature fusion and class weight loss for skin lesion classification},
  journal={Comput. Biol. Med.},
  volume={176},
  pages={108594},
  month={Jun.},
  year={2024}
}

@article{114,
  author={Y. Xie and J. Zhang and Y. Xia and C. Shen},
  title={A mutual bootstrapping model for automated skin lesion segmentation and classification},
  journal={IEEE Trans. Med. Imag.},
  volume={39},
  number={7},
  pages={2482--2493},
  year={2020}
}

@article{122,
  author={A. C. F. Gouabou and R. Iguernaissi and J.-L. Damoiseaux and A. Moudafi and D. Merad},
  title={End-to-end decoupled training: A robust deep learning method for long-tailed classification of dermoscopic images for skin lesion classification},
  journal={Electronics},
  volume={11},
  number={20},
  year={2022}
}

@article{HPDT,
  author={Z. Yu and T. D. Nguyen and L. Ju and Y. Gal and M. Sashindranath and P. Bonnington and L. Zhang and V. Mar and Z. Ge},
  title={Hierarchical skin lesion image classification with prototypical decision tree},
  journal={NPJ Digit. Med.},
  volume={8},
  number={1},
  year={2025}
}

@inproceedings{MedCLIP,
  author={Z. Wang and Z. Wu and D. Agarwal and J. Sun},
  title={MedCLIP: Contrastive learning from unpaired medical images and text},
  booktitle={Proc. Conf. Empir. Methods Nat. Lang. Process.},
  pages={3876--3887},
  month = {Dec.},
  year={2022}
}

@inproceedings{PubMedCLIP,
  author={S. Eslami and C. Meinel and G. de Melo},
  title={PubMedCLIP: How much does {CLIP} benefit visual question answering in the medical domain?},
  booktitle={Findings Assoc. Comput. Linguist. EACL},
  month = {May.},
  pages={1151--1163},
  year={2023}
}

@inproceedings{BioViL,
  author={B. Boecking and N. Usuyama and S. Bannur and D. C. Castro and A. Schwaighofer and S. L. Hyland and M. Wetscherek and T. Naumann and A. V. Nori and J. Alvarez-Valle and H. Poon and O. Oktay},
  title={Making the most of text semantics to improve biomedical vision-language processing},
  booktitle={Proc. Eur. Conf. Comput. Vis.},
  pages={1--21},
  year={2022}
}

@article{meta1,
  author={Z. Lu and S. Xu and K. Yan and X. Cai and C. Zhang and Y. Li and A. Stefanidis and A. Nguyen and J. Su},
  title={SkinCLIP-VL: Consistency-aware vision-language learning for multimodal skin cancer diagnosis},
  journal={arXiv:2603.21010},
  year={2026}
}

@article{meta2,
  author={A. Das and V. Agarwal and N. P. Shetty},
  title={Comparative analysis of multimodal architectures for effective skin lesion detection using clinical and image data},
  journal={Front. Artif. Intell.},
  volume={8},
  year={2025}
}

@inproceedings{meta3,
  author={Y. Zhang and Y. Xie and H. Wang and J. C. Avery and M. L. Hull and G. Carneiro},
  title={A novel perspective for multi-modal multi-label skin lesion classification},
  booktitle={Proc. IEEE/CVF Winter Conf. Appl. Comput. Vis.},
  pages={3549--3558},
  year={2025}
}

@inproceedings{GPT-CBM,
  author={C. Patrício and L. F. Teixeira and J. C. Neves},
  title={Towards concept-based interpretability of skin lesion diagnosis using vision-language models},
  booktitle={Proc. IEEE Int. Symp. Biomed. Imag. (ISBI)},
  pages={1--5},
  year={2024}
}

@article{ChatGPT,
  author={OpenAI},
  title={{GPT-4} technical report},
  journal={arXiv:2303.08774},
  year={2023}
}

@inproceedings{DisA,
  author={J. Gao and H. Zhao and D. Guo and H. Zha},
  title={Distribution alignment optimization through neural collapse for long-tailed classification},
  booktitle={Proc. Int. Conf. Mach. Learn.,},
  volume = {235},
  pages={14969--14987},
  month = {Jul.},
  year={2024}
}

@article{sohail2021multilevel,
  author  = {S. A. Sohail and F. A. Bukhsh and M. van Keulen},
  title   = {Multilevel privacy assurance evaluation of healthcare metadata},
  journal = {Appl. Sci.},
  volume  = {11},
  number  = {22},
  year    = {2021}
}

@article{NeuralCollapse,
  author={V. Papyan and X. Y. Han and D. L. Donoho},
  title={Prevalence of neural collapse during the terminal phase of deep learning training},
  journal={Proc. Natl. Acad. Sci. USA},
  volume={117},
  number={40},
  pages={24652--24663},
  year={2020}
}

@inproceedings{SimPLE,
  author={Y. Wen and W. Liu and Y. Feng and B. Raj and R. Singh and A. Weller and M. J. Black and B. Sch{\"o}lkopf},
  title={Pairwise similarity learning is {SimPLE}},
  booktitle={Proc. IEEE/CVF Int. Conf. Comput. Vis. (ICCV)},
  pages={5285--5295},
  year={2023}
}

@inproceedings{bao2018classification,
  author={H. Bao and G. Niu and M. Sugiyama},
  title={Classification from pairwise similarity and unlabeled data},
  booktitle={Proc. 35th Int. Conf. Mach. Learn.},
  pages={452--461},
  month = {Jul.},
  year={2018}
}

@article{yao2022single,
  author={P. Yao and S. Shen and M. Xu and P. Liu and F. Zhang and J. Xing and P. Shao and B. Kaffenberger and R. X. Xu},
  title={Single model deep learning on imbalanced small datasets for skin lesion classification},
  journal={IEEE Trans. Med. Imag.},
  volume={41},
  number={5},
  pages={1242--1254},
  year={2022}
}

@article{yue2023toward,
  author={G. Yue and P. Wei and T. Zhou and Q. Jiang and W. Yan and T. Wang},
  title={Toward multicenter skin lesion classification using deep neural network with adaptively weighted balance loss},
  journal={IEEE Trans. Med. Imag.},
  volume={42},
  number={1},
  pages={119--131},
  year={2023}
}

@article{yu2017automated,
  author={L. Yu and H. Chen and Q. Dou and J. Qin and P. A. Heng},
  title={Automated melanoma recognition in dermoscopy images via very deep residual networks},
  journal={IEEE Trans. Med. Imag.},
  volume={36},
  number={4},
  pages={994--1004},
  year={2017}
}

@article{zhang2019attention,
  author={J. Zhang and Y. Xie and Y. Xia and C. Shen},
  title={Attention residual learning for skin lesion classification},
  journal={IEEE Trans. Med. Imag.},
  volume={38},
  number={9},
  pages={2092--2103},
  year={2019}
}

@article{xie2017melanoma,
  author={F. Xie and H. Fan and Y. Li and Z. Jiang and R. Meng and A. Bovik},
  title={Melanoma classification on dermoscopy images using a neural network ensemble model},
  journal={IEEE Trans. Med. Imag.},
  volume={36},
  number={3},
  pages={849--858},
  year={2017}
}

@article{BCN20000,
  title={Bcn20000: Dermoscopic lesions in the wild},
  author={Hern{\'a}ndez-P{\'e}rez, Carlos and Combalia, Marc and Podlipnik, Sebastian and Codella, Noel CF and Rotemberg, Veronica and Halpern, Allan C and Reiter, Ofer and Carrera, Cristina and Barreiro, Alicia and Helba, Brian and others},
  journal={Scientific data},
  volume={11},
  number={1},
  pages={641},
  year={2024}
}

@article{Derm7pt,
  author={Kawahara, Jeremy and Daneshvar, Sara and Argenziano, Giuseppe and Hamarneh, Ghassan},
  journal={IEEE Journal of Biomedical and Health Informatics}, 
  title={Seven-Point Checklist and Skin Lesion Classification Using Multitask Multimodal Neural Nets}, 
  year={2019},
  volume={23},
  number={2},
  pages={538-546} 
}

\end{document}